\pdfoutput=1
\documentclass{article}

\usepackage{microtype}
\usepackage{graphicx}
\usepackage{subcaption}
\usepackage{booktabs}
\usepackage{tabularx}
\usepackage{colortbl}
\usepackage{placeins}
\usepackage{hyperref}

\usepackage{preprint}
\usepackage{fontawesome5}
\hypersetup{
  pdftitle={Towards Generalist 6-DoF Grasp Quality Estimation via Equivariant Heterogeneous Graph Networks},
  pdfauthor={Jibao Yuan, Zixiang Zhao, Wensong Xu, Chao Xu, Xieyuanli Chen, Longwen Chen, Chuang Cheng, Shaofei Chen},
  pdfsubject={Preprint},
}

\usepackage{amsmath}
\usepackage{amssymb}
\usepackage{mathtools}
\usepackage{amsthm}
\usepackage[capitalize,noabbrev]{cleveref}
\definecolor{gaincolor}{HTML}{15803D}
\definecolor{oursbg}{HTML}{EEF4FB}
\newcommand{\ug}[1]{{\scriptsize\textcolor{gaincolor}{($\uparrow$#1)}}}
\newcolumntype{Y}{>{\centering\arraybackslash}X}
\newcommand{\ssep}{\,/\,}
\newcommand{\parhead}[1]{\par\vspace{0pt plus 1.5pt}\noindent\textbf{#1}}
\renewcommand{\algorithmicrequire}{\textbf{Input:}}
\renewcommand{\algorithmicensure}{\textbf{Output:}}
\renewcommand{\algorithmiccomment}[1]{\hfill{\footnotesize\textcolor{black!55}{$\triangleright$~#1}}}
\newcommand{\monobold}[1]{{\fontfamily{lmtt}\bfseries\selectfont #1}}

\theoremstyle{plain}
\newtheorem{theorem}{Theorem}[section]
\newtheorem{proposition}[theorem]{Proposition}

\theoremstyle{definition}

\theoremstyle{remark}
\newtheorem{remark}[theorem]{Remark}

\preprinttitlerunning{Towards Generalist 6-DoF Grasp Quality Estimation}

\begin{document}

\twocolumn[
  \preprinttitle{Towards Generalist 6-DoF Grasp Quality Estimation via Equivariant Heterogeneous Graph Networks}
  \vspace{-0.22in}
  \begin{center}
    {\normalfont\large\bfseries
      Jibao Yuan\textsuperscript{*},\enspace
      Zixiang Zhao\textsuperscript{*},\enspace
      Wensong Xu,\enspace
      Chao Xu,\\
      Xieyuanli Chen,\enspace
      Longwen Chen,\enspace
      Chuang Cheng,\enspace
      Shaofei Chen\textsuperscript{\textdagger}}\par\vspace{3pt}
    {\normalfont\small
      College of Intelligence Science and Technology, National University of Defense Technology}\par\vspace{2pt}
    {\normalfont\footnotesize
      \textsuperscript{*}Equal contribution; \textsuperscript{\textdagger}Corresponding author}\par\vspace{3pt}
    {\normalfont\footnotesize
      \faGithub\ \textbf{Code:} \href{https://github.com/Minakanmi-Yuki/GenRe}{\monobold{https://github.com/Minakanmi-Yuki/GenRe}}}
  \end{center}
  \preprintkeywords{Robotic Manipulation, 6-DoF Grasping, Grasp Quality Estimation, Equivariant Graph Neural Networks}
  \vskip 0.08in
]

\begin{abstract}
6-DoF grasping in clutter requires both pose generation and quality estimation. Modern detectors achieve strong pose generation, yet inaccurate quality estimation remains the primary bottleneck to reliable execution. While post-hoc re-ranking alleviates this bottleneck, existing methods rely on detector-specific pose distributions, which limits generalization. We develop \textsc{GenRe}, an efficient, scalable, and unified framework for training and benchmarking grasp quality estimation. Within \textsc{GenRe}, we propose \textsc{GE-HGN}, a lightweight, plug-and-play generalist estimator that models gripper-surface geometry with an equivariant heterogeneous graph network. On GraspNet-1Billion, it beats 18 baselines and raises average precision (AP) by $+13.7$/$+11.1$ on RealSense/Kinect. On EconomicGrasp, it adds $+11.3$/$+11.0$ to $63.3$/$56.2$. In zero-shot transfer, it gains $+14.8$/$+10.7$ on unseen detectors, $+4.6$/$+4.4$ on GraspClutter6D, and $+14.3\%$ in real-world success.
\end{abstract}

\section{Introduction}
\label{sec:intro}

Grasping in clutter is fundamental to robotic manipulation across industrial bin picking, warehouse automation, and household service \citep{ciocarlie2014household,mahler2019learning,davella2024cepb}. Advances in depth sensing and spatial representations drive rapid progress in learning-based 6-DoF grasp detection \citep{bohg2014datadriven,kleeberger2020survey,newbury2023deep}. Modern detectors achieve strong 6-DoF pose generation across cluttered scenes.

Reliable grasping requires not only strong pose generation, but also accurate quality estimation. For quality estimation, prior work follows three paradigms: \emph{end-to-end} detectors jointly predict poses and quality \citep{wang2021graspness,wu2024economic,chen2024rngnet}, \emph{sampling-and-evaluation} methods train a dedicated evaluator \citep{tenpas2017grasp,mousavian20196dof,moghadam2025gtg2}, and \emph{post-hoc} methods refine frozen-detector scores \citep{kent2018pairwiseranking,wei2021gpr,yuan2026grare}.

\begin{figure}[!t]
  \centering
  \includegraphics[width=\columnwidth]{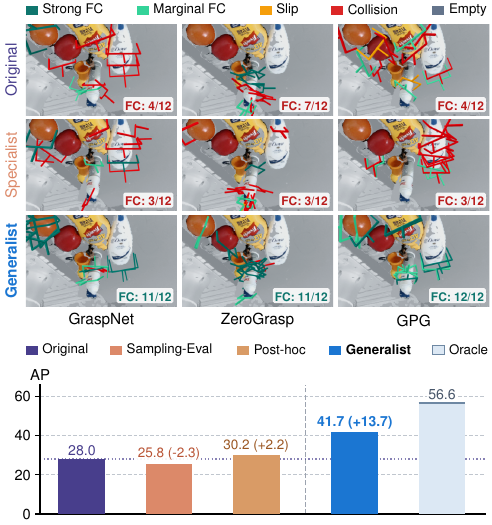}
  \caption{\textbf{Cross-detector grasp quality estimation on GraspNet-1Billion.}
  \emph{Top:} Top-12 poses on one scene across three detectors (FC: force closure).
  \emph{Bottom:} Mean average precision (AP) across 19 RealSense detectors.
  Existing paradigms struggle to generalize across detectors, whereas \emph{Generalist} narrows the gap to \emph{Oracle}.}
  \label{fig:teaser}
\end{figure}

\begin{figure*}[!t]
  \centering
  \includegraphics[width=\textwidth]{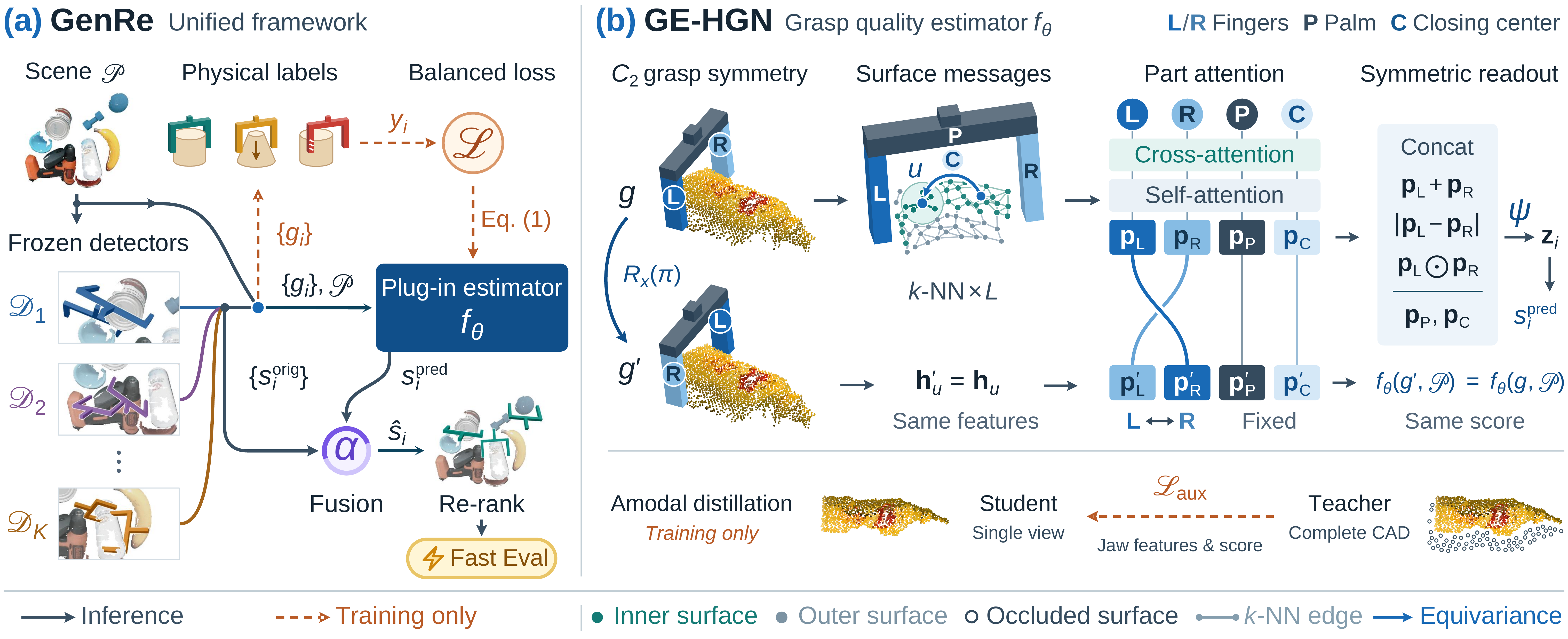}
  \caption{\textbf{Method overview.} (a)~\textsc{GenRe} trains a plug-in estimator with balanced physical supervision, then fuses scores for grasp re-ranking.
  (b)~\textsc{GE-HGN} pairs $C_2$-invariant surface message passing with equivariant part attention ($\mathrm{L}\leftrightarrow\mathrm{R}$), symmetric readout, and training-only amodal distillation.}
  \label{fig:method}
\end{figure*}

Despite their success, all three paradigms fall short across heterogeneous detectors (Figure~\ref{fig:teaser}). On GraspNet-1Billion \citep{fang2020graspnet,fang2023robust}, \emph{end-to-end} detectors couple pose generation with scoring and cannot re-score others. Original rankings also lag far behind oracle re-ranking. Even on the same scene, detectors produce distinct pose distributions. Under these shifts, pretrained \emph{sampling-and-evaluation} evaluators drop below original rankings. Detector-specific \emph{post-hoc} re-rankers gain little. Yet grasp quality depends on contact and collision geometry, not on how poses are generated. This raises a key question: \emph{Can one quality estimator generalize across heterogeneous detectors?}

To answer this question, we introduce \textsc{GenRe}, a unified framework for training and benchmarking grasp quality estimation, and \textsc{GE-HGN}, a generalist estimator. \textsc{GE-HGN} decouples scoring from detector biases, transfers reliably across detectors (Figure~\ref{fig:teaser}), and lifts state-of-the-art AP. Our contributions are as follows:
\begin{itemize}
  \item We introduce \textsc{GenRe}, a unified framework with 384.1M labeled poses and 18 baselines. It accelerates total training by $9.0\times$ and evaluation by $85\times$.
  \item We propose \textsc{GE-HGN}, a lightweight generalist estimator that pairs parallel-jaw equivariance with heterogeneous gripper-surface graphs.
  \item We show that \textsc{GE-HGN} lifts average RealSense/Kinect AP by $+13.7$/$+11.1$ on GraspNet-1Billion and raises EconomicGrasp \citep{wu2024economic} to $63.3$/$56.2$. In zero-shot transfer, it adds $+14.8$/$+10.7$ AP on unseen detectors, $+4.6$/$+4.4$ on GraspClutter6D, and $+14.3\%$ real-world grasp success.
\end{itemize}

\section{Preliminaries}
\label{sec:prelim}

\parhead{6-DoF Grasp Detection.}
Given a single-view point cloud $\mathcal{P} \subset \mathbb{R}^3$, a 6-DoF detector $\mathcal{D}$ outputs $M$ parallel-jaw grasps $\{(g_i, s_i^{\mathrm{orig}})\}_{i=1}^{M}$, each pairing a pose $g_i$ with an original score $s_i^{\mathrm{orig}} \in \mathbb{R}$ \citep{fang2020graspnet}. Each pose $g_i = (\mathbf{R}_i, \mathbf{t}_i, w_i, d_i)$ specifies orientation $\mathbf{R}_i \in \mathrm{SO}(3)$, translation $\mathbf{t}_i \in \mathbb{R}^3$, width $w_i > 0$, and depth $d_i > 0$. Predicted poses are ranked by $s_i^{\mathrm{orig}}$ and filtered via non-maximum suppression (NMS) for execution.

\parhead{Grasp Quality Estimation.}
Physically, a valid grasp must establish collision-free finger contact and achieve force closure \citep{nguyen1988constructing,ferrari1992planning}, where a smaller minimum friction coefficient $\mu_i \ge 0$ indicates higher stability \citep{roa2015grasp,mahler2017dexnet2}. Keeping $\mathcal{D}$ and $\{g_i\}_{i=1}^{M}$ frozen, a post-hoc estimator $f_\theta(g_i, \mathcal{P}) \in \mathbb{R}$ predicts quality from pose and scene geometry to yield refined scores $\hat{s}_i$ for re-ranking.

\section{Method}
\label{sec:method}

Figure~\ref{fig:method} illustrates the \textsc{GenRe} framework and the \textsc{GE-HGN} estimator. Below, Section~\ref{sec:genre} presents \textsc{GenRe}, Section~\ref{sec:gehgn} details the equivariant heterogeneous graph of \textsc{GE-HGN}, and Section~\ref{sec:diff} contrasts our design with prior work.

\subsection{\textsc{GenRe} Framework}
\label{sec:genre}

\parhead{Physical Labeling.}
Heterogeneous detectors $\{\mathcal{D}_k\}_{k=1}^{K}$ differ in pose definitions and score distributions. For detector-agnostic scoring, \textsc{GenRe} maps poses to the canonical form $g_i$ and strips $s_i^{\mathrm{orig}}$. Each aligned pose is labeled offline on GraspNet-1Billion via \texttt{graspnetAPI} \citep{fang2020graspnet}. This records its minimum friction coefficient $\mu_i$ and binary collision and empty indicators $c_i, e_i \in \{0, 1\}$.

\parhead{Balanced Training.}
From $(\mu_i, c_i, e_i)$, \textsc{GenRe} assigns $y_i = 1.4 - \mu_i$ to force-closure grasps ($\mu_i \in [0, 1.2]$), $0$ to collision-free slips, and $-0.2$ to collisions or empty grasps. This offset separates valid grasps from slips and failures by uniform $0.2$ margins. For efficiency, \textsc{GenRe} loads each point cloud $\mathcal{P}$ once and pools poses across $\{\mathcal{D}_k\}_{k=1}^{K}$. We train any plug-in estimator $s_i^{\mathrm{pred}} = f_\theta(g_i, \mathcal{P})$ via
\begin{equation}
  \label{eq:genre_loss}
  \mathcal{L} = \mathcal{L}_{\mathrm{reg}} + \lambda_{\mathrm{rank}}\mathcal{L}_{\mathrm{rank}} + \lambda_{\mathrm{cls}}\mathcal{L}_{\mathrm{cls}} + \lambda_{\mathrm{aux}}\mathcal{L}_{\mathrm{aux}}.
\end{equation}
Here, $\mathcal{L}_{\mathrm{reg}}$ and $\mathcal{L}_{\mathrm{rank}}$ are pointwise regression and pairwise ranking losses \citep{burges2005ranknet,kent2018pairwiseranking} on $y_i$. In addition, $\mathcal{L}_{\mathrm{cls}}$ supervises $(c_i, e_i)$ via binary cross-entropy, while $\mathcal{L}_{\mathrm{aux}}$ reserves a model-specific auxiliary term. Across $\{\mathcal{D}_k\}_{k=1}^{K}$, pose counts vary widely and infeasible grasps outnumber valid ones. \textsc{GenRe} thus balances $\mathcal{L}_{\mathrm{reg}}$ and $\mathcal{L}_{\mathrm{rank}}$ across detectors and physical categories.

\parhead{Score Fusion.}
At inference, $f_\theta$ predicts $s_i^{\mathrm{pred}}$ independently of $s_i^{\mathrm{orig}}$, yet well-calibrated detectors still provide complementary priors. To align scales and bound outliers, \textsc{GenRe} normalizes $s_i^{\mathrm{orig}}$ and $s_i^{\mathrm{pred}}$ into $\tilde{s}_i^{\mathrm{orig}}$ and $\tilde{s}_i^{\mathrm{pred}}$ via Winsorized Z-scores. It then fuses them linearly via
\begin{equation}
  \label{eq:score_fusion}
  \hat{s}_i = (1 - \alpha)\,\tilde{s}_i^{\mathrm{orig}} + \alpha\,\tilde{s}_i^{\mathrm{pred}},
\end{equation}
where $\alpha \in [0, 1]$ is the fusion weight.

\parhead{Fast Evaluation.}
In \texttt{graspnetAPI}, repeated mesh loading and sequential verification slow down multi-detector benchmarking. To accelerate official AP evaluation, \textsc{GenRe} caches scene geometry and runs collision and force-closure checks in parallel.

\subsection{\textsc{GE-HGN} Architecture}
\label{sec:gehgn}

Within \textsc{GenRe}, \textsc{GE-HGN} instantiates $f_\theta$ via equivariant graph construction, surface message passing, symmetric part readout, and amodal distillation.

\parhead{Graph Construction.}
Homogeneous point clouds mix finger contact with palm collision cues. We instead build a heterogeneous graph \citep{hu2020hgt} around $g_i$. Points in inner and outer gripper boxes form $k$-NN surface nodes, and part nodes $\{\mathrm{L}, \mathrm{R}, \mathrm{P}, \mathrm{C}\}$ denote the fingers, palm, and closing center. Under the $C_2$ $\pi$-rotation $R_x(\pi)$ ($g \to g'$) \citep{zhu2022sample,hu2025orbitgrasp}, surface and edge features $\mathbf{h}_u^{(0)}, \mathbf{e}_{uv}$ stay invariant, while finger features $\mathbf{p}_{\mathrm{L}}^{(0)}, \mathbf{p}_{\mathrm{R}}^{(0)}$ swap equivariantly \citep{satorras2021egnn}.

\begin{algorithm}[!t]
  \caption{Grasp re-ranking with \textsc{GE-HGN}}
  \label{alg:inference}
  \small
  \begin{algorithmic}[1]
    \REQUIRE Point cloud $\mathcal{P}$, grasps $\{(g_i, s_i^{\mathrm{orig}})\}_{i=1}^{M}$, weight $\alpha$
    \ENSURE Re-ranked grasps after NMS
    \STATE Map $\{g_i\}$ to canonical poses; strip $\{s_i^{\mathrm{orig}}\}$
    \STATE Voxelize $\mathcal{P}$ once in camera frame \COMMENT{$C_2$-invariant}
    \FOR{each pose $g_i$ in parallel}
      \STATE Crop boxes; build $(\mathbf{h}_u^{(0)}, \mathbf{e}_{uv})$ and $\{\mathrm{L},\mathrm{R},\mathrm{P},\mathrm{C}\}$
      \STATE Run $L$-layer surface GNN $\to \mathbf{h}_u^{(L)}$ \COMMENT{Eq.~\eqref{eq:surface_mp}}
      \STATE Part cross- and self-attention $\to \{\mathbf{p}_m\}$ \COMMENT{$\mathrm{L}\!\leftrightarrow\!\mathrm{R}$}
      \STATE Symmetric readout $\to \mathbf{z}_i, s_i^{\mathrm{pred}}$ \COMMENT{Eq.~\eqref{eq:part_readout}}
    \ENDFOR
    \STATE Winsorized Z-score $s^{\mathrm{orig}}, s^{\mathrm{pred}}$; fuse $\hat{s}_i$ \COMMENT{Eq.~\eqref{eq:score_fusion}}
    \STATE \textbf{return} poses sorted by $\hat{s}_i$ and filtered via NMS
  \end{algorithmic}
\end{algorithm}

\parhead{Surface Message Passing.}
Since $\mathbf{h}_u^{(0)}$ encodes only isolated points, we apply an $L$-layer graph neural network (GNN) \citep{gilmer2017neural,wang2019dgcnn} over $k$-NN neighborhoods $\mathcal{N}(u)$ to aggregate local context. Each layer computes edge-gated messages $\mathbf{m}_{uv}^{(l)}$ from $(\mathbf{h}_u^{(l)}, \mathbf{h}_v^{(l)}, \mathbf{e}_{uv})$ and combines mean and max aggregation \citep{corso2020pna} to capture regional geometry and collision cues:
\begin{equation}
  \label{eq:surface_mp}
  \mathbf{h}_u^{(l+1)} = \mathbf{h}_u^{(l)} + \phi\bigl([\mathbf{h}_u^{(l)},\, \operatorname*{mean}_{v{\in}\mathcal{N}(u)}\mathbf{m}_{uv}^{(l)},\, \max_{v{\in}\mathcal{N}(u)}\mathbf{m}_{uv}^{(l)}]\bigr),
\end{equation}
where $\phi$ is an MLP. After $L$ layers, this produces $C_2$-invariant surface features $\mathbf{h}_u^{(L)}$.

\parhead{Symmetric Part Readout.}
To extract part-specific cues from $\{\mathbf{h}_u^{(L)}\}$, each part node $m \in \{\mathrm{L}, \mathrm{R}, \mathrm{P}, \mathrm{C}\}$ applies cross-attention with part-to-surface relative geometry \citep{vaswani2017attention}. A self-attention layer then models coordination across the four parts to produce $\{\mathbf{p}_{\mathrm{L}}, \mathbf{p}_{\mathrm{R}}, \mathbf{p}_{\mathrm{P}}, \mathbf{p}_{\mathrm{C}}\}$. Since $C_2$ rotation swaps $\mathbf{p}_{\mathrm{L}}$ and $\mathbf{p}_{\mathrm{R}}$ while fixing $\mathbf{p}_{\mathrm{P}}$ and $\mathbf{p}_{\mathrm{C}}$, we preserve score invariance via a symmetric readout \citep{zaheer2017deepsets}:
\begin{equation}
  \label{eq:part_readout}
  \mathbf{z}_i = \psi\bigl([\mathbf{p}_{\mathrm{L}} + \mathbf{p}_{\mathrm{R}},\, |\mathbf{p}_{\mathrm{L}} - \mathbf{p}_{\mathrm{R}}|,\, \mathbf{p}_{\mathrm{L}} \odot \mathbf{p}_{\mathrm{R}},\, \mathbf{p}_{\mathrm{P}},\, \mathbf{p}_{\mathrm{C}}]\bigr),
\end{equation}
where $\psi$ is an MLP. Linear heads predict $s_i^{\mathrm{pred}}$ and $\mathcal{L}_{\mathrm{cls}}$ logits. Appendix~\ref{app:proof} proves exact $C_2$ invariance.

\parhead{Amodal Distillation.}
Occlusion in single-view point clouds $\mathcal{P}$ hides unseen surfaces and leaves contact quality and hidden collisions ambiguous. During training, we distill 3D completion priors \citep{varley2017shape,lundell2019robust} from a privileged teacher \citep{lopezpaz2016unifying} on complete CAD models via an auxiliary objective:
\begin{equation}
  \label{eq:amodal_loss}
  \mathcal{L}_{\mathrm{aux}} = \mathcal{L}_{\mathrm{priv}} + \beta_1\mathcal{L}_{\mathrm{kd}} + \beta_2\mathcal{L}_{\mathrm{occ}},
\end{equation}
where $\mathcal{L}_{\mathrm{priv}}$, $\mathcal{L}_{\mathrm{kd}}$, and $\mathcal{L}_{\mathrm{occ}}$ respectively optimize the teacher score, align finger embeddings and predictions, and supervise occluded physical properties. Distillation runs only during training and adds zero inference overhead. Algorithm~\ref{alg:inference} summarizes inference.

\subsection{Differences from Prior Work}
\label{sec:diff}

% Placed on Page 3 so Table 2 (full-width) floats to the top of Page 4.
\setcounter{table}{1}
\begin{table*}[!t]
  \caption{\textbf{AP gains of \textsc{GE-HGN} across representative detectors.} Cells report RealSense / Kinect AP as $\text{Refined}$\ug{$\Delta$} relative to original scores. Full results across all 35 evaluation suites are provided in Appendix~\ref{app:full_bench}.}
  \label{tab:bench_detectors}
  \centering
  \small
  \renewcommand{\arraystretch}{1.04}
  \setlength{\tabcolsep}{3pt}
  \begin{tabularx}{\textwidth}{lYYYY}
    \toprule
    Detector & Seen & Similar & Novel & Average \\
    \midrule
    EconomicGrasp & 82.7\ug{13.4}\ssep 77.7\ug{13.9} & 74.0\ug{12.5}\ssep 65.0\ug{12.6} & 33.2\ug{8.0}\ssep 26.0\ug{6.4} & 63.3\ug{11.3}\ssep 56.2\ug{11.0} \\
    RNGNet & 81.5\ug{6.2}\ssep 79.4\ug{5.9} & 72.8\ug{5.8}\ssep 63.3\ug{4.1} & 33.9\ug{1.9}\ssep 28.2\ug{1.8} & 62.7\ug{4.6}\ssep 57.0\ug{3.9} \\
    GraspNet & 71.9\ug{24.1}\ssep 60.0\ug{18.0} & 65.2\ug{22.4}\ssep 52.4\ug{14.9} & 28.9\ug{11.9}\ssep 18.8\ug{6.6} & 55.3\ug{19.5}\ssep 43.7\ug{13.1} \\
    RGBMatters & 63.6\ug{31.4}\ssep 59.6\ug{26.4} & 56.5\ug{26.2}\ssep 51.8\ug{21.3} & 25.7\ug{12.1}\ssep 21.7\ug{7.5} & 48.6\ug{23.2}\ssep 44.4\ug{18.4} \\
    GSNet & 60.5\ug{21.0}\ssep 49.9\ug{14.4} & 57.6\ug{19.7}\ssep 42.4\ug{11.9} & 23.7\ug{9.4}\ssep 13.6\ug{4.6} & 47.3\ug{16.7}\ssep 35.3\ug{10.3} \\
    GraspGen & 58.8\ug{39.4}\ssep 54.8\ug{33.0} & 52.7\ug{33.4}\ssep 51.7\ug{30.5} & 22.6\ug{14.5}\ssep 17.9\ug{9.2} & 44.7\ug{29.1}\ssep 41.5\ug{24.2} \\
    GPG & 50.0\ug{33.6}\ssep 49.6\ug{35.0} & 47.4\ug{33.4}\ssep 38.1\ug{25.1} & 22.1\ug{14.8}\ssep 15.8\ug{9.7} & 39.8\ug{27.3}\ssep 34.5\ug{23.3} \\
    Contact-GraspNet & 44.4\ug{23.5}\ssep 46.1\ug{19.8} & 40.6\ug{21.2}\ssep 40.5\ug{15.3} & 18.3\ug{8.9}\ssep 15.2\ug{5.9} & 34.4\ug{17.8}\ssep 34.0\ug{13.7} \\
    \bottomrule
  \end{tabularx}
\end{table*}
\setcounter{table}{0}

Prior estimators either specialize in a single source or depend on detector-specific scores $s_i^{\mathrm{orig}}$ \citep{mousavian20196dof,moghadam2025gtg2,xie2024flexlog,yuan2026grare}. In contrast, \textsc{GenRe} strips $s_i^{\mathrm{orig}}$ from $f_\theta$ and trains across heterogeneous detectors under balanced physical supervision. Architecturally, existing methods aggregate homogeneous point clouds, surface graphs, or local contact edges \citep{liang2019pointnetgpd,huang2023edge,moghadam2025gtg2,murali2025graspgen}. Instead, \textsc{GE-HGN} pairs surface message passing with $C_2$-equivariant part nodes to separate finger contact from palm collisions.

\section{Experiments}
\label{sec:exp}

In \textsc{GenRe}, we evaluate \textsc{GE-HGN} on benchmarks, ablations, zero-shot transfer, mechanism, efficiency, sensitivity and robustness analyses, and real-world grasping.

\subsection{Experimental Setup}
\label{sec:exp_setup}

\parhead{Datasets.}
We train and evaluate on GraspNet-1Billion \citep{fang2020graspnet,fang2023robust}, which contains 190 cluttered tabletop scenes captured by RealSense and Kinect, with 100 scenes for training and 90 test scenes equally divided into \emph{Seen}, \emph{Similar}, and \emph{Novel} splits. For cross-dataset transfer beyond tabletops, we also evaluate zero-shot on the GraspClutter6D \emph{Cross-Object} split \citep{back2025graspclutter6d}, which covers 235 densely cluttered \emph{Table}, \emph{Bin}, and \emph{Shelf} scenes.

\begin{table}[!t]
  \caption{\textbf{Comparison with representative baselines in \textsc{GenRe}.} Cells report RealSense / Kinect AP averaged across 19 RealSense and 16 Kinect detectors. Full results are provided in Appendix~\ref{app:full_bench}.}
  \label{tab:bench_estimators}
  \centering
  \footnotesize
  \renewcommand{\arraystretch}{1.04}
  \setlength{\tabcolsep}{2.4pt}
  \begin{tabularx}{\columnwidth}{lcccY}
    \toprule
    Estimator & Seen & Similar & Novel & Average \\
    \midrule
    \emph{Original} & 36.6/29.1 & 32.8/25.8 & 14.7/10.5 & 28.04/21.80 \\
    \midrule
    VN-EdgeGrasp & 44.7/36.5 & 39.3/30.3 & 18.2/11.8 & 34.03/26.20 \\
    PointNetGPD & 46.5/37.8 & 41.8/32.9 & 19.4/12.9 & 35.93/27.87 \\
    GraspGen & 49.6/40.8 & 41.6/33.5 & 17.8/12.6 & 36.33/28.97 \\
    SE(3)-Dif & 51.1/42.1 & 41.4/32.9 & 17.9/12.7 & 36.81/29.27 \\
    6-DoF GraspNet & 48.9/38.8 & 42.8/33.0 & 19.2/13.5 & 36.98/28.44 \\
    GTG 2.0 & 50.6/40.9 & 46.2/36.2 & 21.5/14.6 & 39.41/30.57 \\
    GIGA & 52.8/42.8 & 45.7/35.8 & 20.6/14.3 & 39.68/30.97 \\
    NeuGraspNet & 52.8/43.3 & 46.1/36.5 & 21.2/14.9 & 40.02/31.55 \\
    \rowcolor{oursbg}\textsc{GE-HGN} & \textbf{54.2}/\textbf{45.0} & \textbf{48.5}/\textbf{38.4} & \textbf{22.4}/\textbf{15.4} & \textbf{41.70}/\textbf{32.93} \\
    \midrule
    \emph{Oracle} & \emph{64.6/54.8} & \emph{61.2/52.4} & \emph{43.9/34.2} & \emph{56.56/47.16} \\
    \bottomrule
  \end{tabularx}
\end{table}
\setcounter{table}{2}

\parhead{Baselines.}
We compare \textsc{GE-HGN} against 18 baseline estimators in \textsc{GenRe}, covering analytic \citep{tenpas2018using}, point \citep{liang2019pointnetgpd}, graph \citep{moghadam2025gtg2}, volumetric \citep{jiang2021giga}, generative \citep{urain2023se3dif}, and equivariant \citep{huang2023edge} methods. In addition, we report unrefined \emph{Original} and \emph{Oracle} ranked by ground-truth grasp quality.

\parhead{Training.}
On the GraspNet-1Billion training split, \textsc{GenRe} provides 204.1M offline-labeled poses across both cameras. We train all learned estimators from scratch independently per camera for 80 epochs with AdamW \citep{loshchilov2019adamw}. Each step samples $1{,}024$ balanced poses per frame across detectors and applies random $\pi$-rotations around the approach axis. Full architecture and training hyperparameters are provided in Appendix~\ref{app:impl}.

\parhead{Evaluation.}
On both datasets, we evaluate 19 frozen detectors on RealSense and 16 on Kinect with $\alpha = 0.9$ in Eq.~\eqref{eq:score_fusion} (Appendix~\ref{app:details}). Following the official protocol \citep{fang2020graspnet,back2025graspclutter6d}, we keep the top-50 re-ranked poses after NMS and report mean $\text{AP}_\mu$ over $\mu \in \{0.2, 0.4, \dots, 1.2\}$ averaged across detectors.

\subsection{Benchmark Results}
\label{sec:exp_bench}

\parhead{Estimator Comparison.}
On GraspNet-1Billion, \textsc{GE-HGN} achieves the highest average RealSense/Kinect AP at $41.70$/$32.93$ (Table~\ref{tab:bench_estimators}). Among baseline families, volumetric and graph estimators lead, yet \textsc{GE-HGN} outperforms NeuGraspNet \citep{jauhri2024neugraspnet} by $1.68$/$1.38$ AP and GTG~2.0 \citep{moghadam2025gtg2} by $2.29$/$2.36$. Its $+13.66$/$+11.13$ AP gain over \emph{Original} closes nearly half the gap to \emph{Oracle}.

\parhead{Detector Breakdown.}
\textsc{GE-HGN} consistently boosts diverse detector families on both cameras (Table~\ref{tab:bench_detectors}). For detectors with miscalibrated scores, it raises GraspGen \citep{murali2025graspgen} by $+29.1$/$+24.2$ AP and GPG \citep{tenpas2018using} by $+27.3$/$+23.3$. Even on state-of-the-art detectors, it lifts EconomicGrasp \citep{wu2024economic} to $63.3$/$56.2$ AP and RNGNet \citep{chen2024rngnet} to $62.7$/$57.0$.

\subsection{Ablation Results}
\label{sec:exp_ablation}

\begin{table*}[!t]
  \caption{\textbf{Ablation studies of \textsc{GE-HGN}.} Cells report RealSense / Kinect AP across 19 / 16 detectors. (a)~Single-module ablations with RealSense top-50 $C_2$ rank flip rate ($\%$). (b)~Surface graph depth $L$ and $k$-NN size $k$ with parameter count and per-scene latency.}
  \label{tab:ablation}
  \centering
  \footnotesize
  \renewcommand{\arraystretch}{1.06}
  \setlength{\aboverulesep}{0pt}
  \setlength{\belowrulesep}{0pt}
  \setlength{\extrarowheight}{1pt}
  \setlength{\tabcolsep}{3.5pt}
  \begin{tabularx}{\textwidth}{l>{\hsize=1.00\hsize}Y>{\hsize=1.00\hsize}Y>{\hsize=1.00\hsize}Y>{\hsize=1.18\hsize}Y>{\hsize=0.72\hsize}Y|>{\hspace{3pt}}l>{\hsize=0.85\hsize}Y>{\hsize=1.05\hsize}Y>{\hsize=1.20\hsize}Y}
    \toprule
    \multicolumn{6}{c|}{\textbf{(a) \textsc{GE-HGN} modules}} & \multicolumn{4}{c}{\textbf{(b) Surface graph $(L, k)$}} \\
    \midrule
    Variant & Seen & Sim. & Nov. & Avg. & Flip$\downarrow$ & Config & Params & Lat.\ (ms) & Avg.\ AP \\
    \midrule
    w/o Equiv. & 54.0/44.9 & \textbf{48.6}/38.3 & \textbf{22.5}/\textbf{15.4} & 41.69/32.85 & 19.8 & $L{=}1, k{=}8$ & 0.38M & 0.82/0.86 & 41.50/32.66 \\
    w/o Msg. & 52.9/43.4 & 47.4/37.2 & 21.9/14.8 & 40.71/31.79 & \textbf{0.0} & $L{=}2, k{=}8$ & 0.46M & 0.95/1.02 & 41.62/32.79 \\
    w/o Part & 53.2/44.0 & 48.5/\textbf{38.5} & \textbf{22.5}/15.3 & 41.37/32.61 & \textbf{0.0} & $L{=}3, k{=}4$ & 0.53M & 0.91/0.91 & 41.47/32.73 \\
    w/o Dist. & 54.1/44.9 & 48.4/38.0 & 22.3/\textbf{15.4} & 41.60/32.78 & \textbf{0.0} & $L{=}3, k{=}16$ & 0.53M & 1.56/1.62 & \textbf{41.83}/32.89 \\
    \midrule
    \rowcolor{oursbg}\textsc{GE-HGN} & \textbf{54.2}/\textbf{45.0} & 48.5/38.4 & 22.4/\textbf{15.4} & \textbf{41.70}/\textbf{32.93} & \textbf{0.0} & $L{=}3, k{=}8$ & 0.53M & 1.09/1.16 & 41.70/\textbf{32.93} \\
    \bottomrule
  \end{tabularx}
\end{table*}

\begin{table*}[!t]
  \caption{\textbf{Zero-shot transfer across five unseen detectors $\mathcal{D}_{\mathrm{out}}$.} RealSense / Kinect AP of estimators trained without $\mathcal{D}_{\mathrm{out}}$.}
  \label{tab:zeroshot}
  \centering
  \small
  \renewcommand{\arraystretch}{1.04}
  \setlength{\tabcolsep}{3pt}
  \begin{tabularx}{\textwidth}{lYYYYYY}
    \toprule
    Estimator & HGGD & GraspNet & ZeroGrasp & SE(3)-Dif & GPG & Average \\
    \midrule
    \emph{Original} & 46.49\ssep 42.13 & 35.85\ssep 30.59 & 25.52\ssep 16.46 & 14.38\ssep 9.40 & 12.53\ssep 11.26 & 26.95\ssep 21.97 \\
    \midrule
    PointNetGPD & 40.94\ssep 39.95 & 46.67\ssep 37.30 & 31.18\ssep 19.33 & 21.00\ssep 11.79 & 26.91\ssep 26.16 & 33.34\ssep 26.91 \\
    GTG 2.0 & 50.89\ssep 46.26 & 52.39\ssep 40.72 & 33.73\ssep 21.54 & 23.08\ssep 12.06 & 35.90\ssep 30.12 & 39.20\ssep 30.14 \\
    GIGA & 51.18\ssep 46.39 & 52.65\ssep 41.54 & 34.78\ssep 22.94 & 23.85\ssep 11.99 & 36.31\ssep 31.46 & 39.75\ssep 30.86 \\
    NeuGraspNet & 50.55\ssep 46.38 & 52.98\ssep 41.79 & 34.94\ssep 23.32 & 23.85\ssep 12.17 & 36.98\ssep 31.87 & 39.86\ssep 31.11 \\
    \rowcolor{oursbg}\textsc{GE-HGN} & \textbf{53.06}\ssep\textbf{48.93} & \textbf{55.01}\ssep\textbf{43.22} & \textbf{36.42}\ssep\textbf{24.28} & \textbf{24.81}\ssep\textbf{12.76} & \textbf{39.24}\ssep\textbf{34.16} & \textbf{41.71}\ssep\textbf{32.67} \\
    \midrule
    \emph{Oracle} & \emph{65.52\ssep 63.79} & \emph{72.65\ssep 58.70} & \emph{52.74\ssep 38.56} & \emph{31.22\ssep 16.11} & \emph{55.58\ssep 52.44} & \emph{55.54\ssep 45.92} \\
    \bottomrule
  \end{tabularx}
\end{table*}

\parhead{Module Ablation.}
Surface graph reasoning drives most AP gains of \textsc{GE-HGN}, whereas $C_2$ equivariance ensures rotation consistency (Table~\ref{tab:ablation}a). Removing surface message passing causes the largest AP drop ($0.99$/$1.14$), followed by part readout ($0.33$/$0.32$). Without $C_2$ equivariance, average AP barely changes, yet equivalent $\pi$-rotations flip $19.8\%$ of top-50 poses. Even with $C_2$ data augmentation, non-equivariant baselines still incur $9.0\%$--$19.1\%$ rank flips (Appendix~\ref{app:c2_consistency}). Amodal distillation adds $0.10$/$0.15$ AP from 3D completion priors with zero inference overhead.

\parhead{Graph Ablation.}
Our surface graph balances accuracy against latency across both cameras (Table~\ref{tab:ablation}b). From $L{=}1$ to $L{=}3$, AP rises by $+0.20$/$+0.27$ for only $0.27$/$0.30$\,ms of added latency. Expanding $k$ from $4$ to $8$ gains $+0.23$/$+0.20$ AP, whereas $k{=}16$ slows inference to $1.56$/$1.62$\,ms for only $+0.13$/$-0.04$ AP.

\subsection{Zero-Shot Transfer}
\label{sec:exp_zeroshot}

\begin{figure}[!t]
  \centering
  \includegraphics[width=\columnwidth]{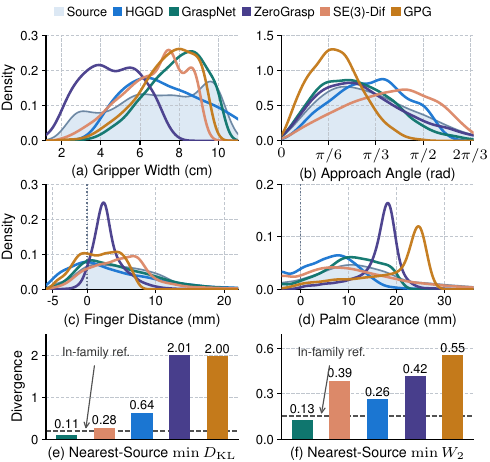}
  \caption{\textbf{Pose distribution shifts of unseen detectors on RealSense.} (a)--(d) Marginal distributions of gripper width, approach angle, finger distance, and palm clearance for the \emph{Source} pool and five unseen detectors. (e)--(f) Closest-source shift measured by minimum KL divergence ($\min D_{\mathrm{KL}}$) and Wasserstein-2 distance ($\min W_2$), with dashed lines showing the in-family reference.}
  \label{fig:zeroshot_shift}
\end{figure}

\parhead{Cross-Detector Transfer.}
We hold out five unseen detectors $\mathcal{D}_{\mathrm{out}}$: HGGD \citep{chen2023hggd}, GraspNet \citep{fang2020graspnet}, ZeroGrasp \citep{iwase2025zerograsp}, SE(3)-Dif \citep{urain2023se3dif}, and GPG \citep{tenpas2018using}. We train each estimator without $\mathcal{D}_{\mathrm{out}}$ and evaluate on $\mathcal{D}_{\mathrm{out}}$. On RealSense, their pose distributions differ from the source pool across all four geometric attributes (Figures~\ref{fig:zeroshot_shift}a--d). Relative to the closest source detector, only GraspNet stays below the in-family reference, whereas ZeroGrasp and GPG reach up to $\min D_{\mathrm{KL}}{=}2.01$ and $\min W_2{=}0.55$ (Figures~\ref{fig:zeroshot_shift}e--f).

Under these pose shifts, \textsc{GE-HGN} achieves the highest AP on every unseen detector and averages $41.71$/$32.67$ (Table~\ref{tab:zeroshot}). It outperforms the strongest baseline, NeuGraspNet, by $1.85$/$1.56$ AP overall and widens the margin to $2.26$/$2.29$ AP on strongly shifted GPG.

\begin{figure}[!t]
  \centering
  \includegraphics[width=\columnwidth]{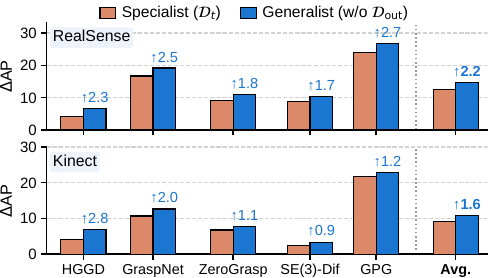}
  \caption{\textbf{Generalist versus specialists on $\mathcal{D}_{\mathrm{out}}$ (instantiated with \textsc{GE-HGN}).} AP gain ($\Delta\text{AP}$) over \emph{Original} on GraspNet-1Billion. \emph{Specialist ($\mathcal{D}_t$)} trains solely on target detector $\mathcal{D}_t \in \mathcal{D}_{\mathrm{out}}$, whereas \emph{Generalist (w/o $\mathcal{D}_{\mathrm{out}}$)} trains on the remaining detectors. Blue labels show gains over \emph{Specialist ($\mathcal{D}_t$)}.}
  \label{fig:spec_vs_gen}
\end{figure}

\parhead{Generalist vs.\ Specialists.}
With the same architecture, generalist supervision surpasses detector-specific specialization even under zero-shot transfer (Figure~\ref{fig:spec_vs_gen}). \emph{Generalist (w/o $\mathcal{D}_{\mathrm{out}}$)} outperforms \emph{Specialist ($\mathcal{D}_t$)} on all five unseen detectors and averages $2.2$/$1.6$ AP higher on RealSense/Kinect. The margin reaches $2.5$/$2.0$ AP on GraspNet and $2.7$/$1.2$ AP on GPG, and remains $2.3$/$2.8$ AP on HGGD. Detector-specific training samples narrow pose distributions, whereas generalist supervision provides broader coverage of contact and collision geometry.

\parhead{Cross-Dataset Transfer.}
\textsc{GE-HGN} also achieves the highest zero-shot AP on GraspClutter6D ($16.28$/$13.47$) and outperforms the strongest baseline, GTG~2.0, by $0.55$/$0.59$ AP (Table~\ref{tab:gc6d_main}). In constrained \emph{Bin} and \emph{Shelf} scenes, volumetric baselines degrade sharply: GIGA trails \emph{Original} overall, and NeuGraspNet falls behind on RealSense \emph{Shelf}. By contrast, gripper-frame estimators transfer well, and \textsc{GE-HGN} widens its lead over NeuGraspNet to $4.14$/$3.63$ AP. Scene-level volumetric grids are disrupted by unseen bin walls and shelves, whereas local gripper-frame graphs decouple scoring from global workspace layouts.

\parhead{Cross-Camera Transfer.}
On GraspNet-1Billion, \textsc{GE-HGN} exhibits strong cross-sensor generalization under zero-shot transfer. Across the 16 shared detectors, RealSense-to-Kinect transfer lifts \emph{Original} from $21.80$ to $28.44$ AP ($+6.64$), and Kinect-to-RealSense raises it from $24.14$ to $32.27$ AP ($+8.13$). It improves 15 of 16 detectors in both directions. \textsc{GE-HGN} retains $86.4\%$ of its $32.93$ same-sensor Kinect AP and $83.6\%$ of its $38.62$ same-sensor RealSense AP. Local surface graphs capture contact geometry shared across sensors, whereas camera-specific depth noise and surface holes explain the remaining gap.

\begin{figure}[!t]
  \centering
  \includegraphics[width=\columnwidth]{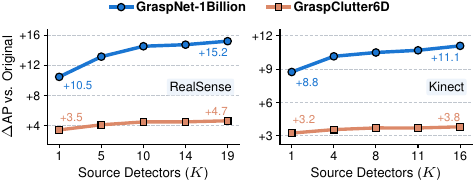}
  \caption{\textbf{Source-pool scaling of \textsc{GE-HGN}.} AP gain over \emph{Original} on unseen detectors $\mathcal{D}_{\mathrm{out}}$ vs.\ $K$.}
  \label{fig:pool_scaling}
\end{figure}

\parhead{Source-Pool Scaling.}
Zero-shot AP gains scale steadily with the source-detector pool size $K$ across both benchmarks (Figure~\ref{fig:pool_scaling}). On GraspNet-1Billion, the AP gain grows from $+10.5$/$+8.8$ at $K{=}1$ to $+15.2$/$+11.1$ with the full pool and nearly saturates by zero-shot $K{=}14$/$11$. Cross-dataset gains on GraspClutter6D follow the same scaling trend and climb from $+3.5$/$+3.2$ to $+4.7$/$+3.8$ AP. As $K$ grows, \textsc{GE-HGN} relies less on detector-specific pose distributions and more on transferable contact geometry.

\subsection{Mechanism Analysis}
\label{sec:exp_mech}

\begin{figure}[!t]
  \centering
  \includegraphics[width=\columnwidth]{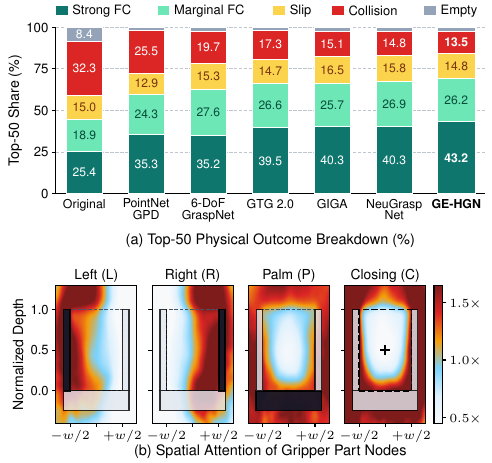}
  \caption{\textbf{Scoring mechanism analysis on GraspNet-1Billion RealSense.} (a) Physical outcome distribution of top-50 poses, with Strong FC ($\mu_i \le 0.4$) and Marginal FC ($0.4 < \mu_i \le 1.2$). (b) Part-to-surface cross-attention in the gripper frame, normalized by uniform attention.}
  \label{fig:mechanism}
\end{figure}

\parhead{Outcome Breakdown.}
On GraspNet-1Billion RealSense, \textsc{GE-HGN} achieves the lowest collision rate and highest strong force-closure rate among top-50 poses (Figure~\ref{fig:mechanism}a). Relative to \emph{Original}, it more than halves collisions ($32.3\%$ to $13.5\%$) and lifts strong force closure ($25.4\%$ to $43.2\%$). Over NeuGraspNet, it adds $2.9\%$ strong force closure with fewer collisions, slips, and marginal poses.

\begin{table}[!t]
  \caption{\textbf{Zero-shot transfer on GraspClutter6D.} RealSense / Kinect AP averaged across 19 / 16 detectors.}
  \label{tab:gc6d_main}
  \centering
  \footnotesize
  \renewcommand{\arraystretch}{1.04}
  \setlength{\tabcolsep}{2.8pt}
  \begin{tabularx}{\columnwidth}{Xcccc}
    \toprule
    Estimator & Table & Bin & Shelf & Average \\
    \midrule
    \emph{Original} & 11.5/9.9 & 13.6/10.0 & 9.9/7.1 & 11.71/9.05 \\
    \midrule
    GIGA & 10.9/9.0 & 13.0/10.2 & 7.9/6.1 & 10.64/8.44 \\
    NeuGraspNet & 12.7/11.1 & 14.1/11.1 & 9.5/7.3 & 12.14/9.84 \\
    PointNetGPD & 14.7/13.3 & 16.4/12.8 & 12.6/9.6 & 14.62/11.94 \\
    GTG 2.0 & 15.8/14.5 & 17.9/14.0 & 13.4/10.1 & 15.73/12.88 \\
    \rowcolor{oursbg}\textsc{GE-HGN} & \textbf{16.5}/\textbf{15.4} & \textbf{18.3}/\textbf{14.2} & \textbf{14.0}/\textbf{10.7} & \textbf{16.28}/\textbf{13.47} \\
    \midrule
    \emph{Oracle} & \emph{27.4/25.5} & \emph{30.0/24.2} & \emph{25.7/19.6} & \emph{27.73/23.19} \\
    \bottomrule
  \end{tabularx}
\end{table}

\parhead{Attention Distribution.}
The four part nodes divide cross-attention between symmetric finger contact and collision cues (Figure~\ref{fig:mechanism}b). Attention for $\mathrm{L}$ and $\mathrm{R}$ symmetrically exceeds $1.5\times$ on contact surfaces near $\pm w/2$. For $\mathrm{P}$ and $\mathrm{C}$, it drops below $0.5\times$ in the closing region and rises above $1.5\times$ around the palm and exterior.

\begin{figure}[!t]
  \centering
  % Keep the rollouts' transparency group local when two PDF figures share a page.
  {\setbox0=\hbox{\includegraphics[width=\columnwidth]{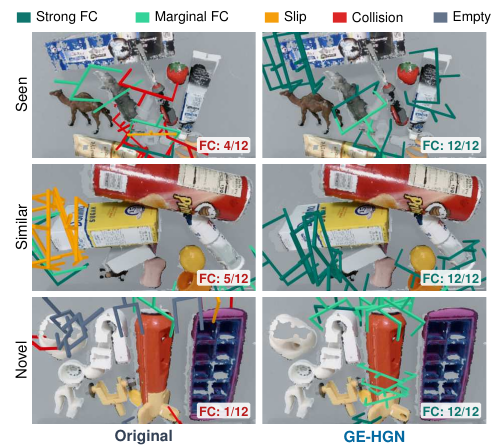}}%
   \immediate\pdfxform0\leavevmode\pdfrefxform\pdflastxform}
  \caption{\textbf{Qualitative re-ranking on GraspNet-1Billion RealSense.} Top-12 poses across \emph{Seen}, \emph{Similar}, and \emph{Novel} scenes, with inset force-closure (FC) counts.}
  \label{fig:qualitative}
\end{figure}

\parhead{Qualitative Cases.}
Consistent with these gains, \textsc{GE-HGN} replaces original collisions, slips, and empty grasps with stable force-closure poses across all three splits (Figure~\ref{fig:qualitative}). In these \emph{Seen}, \emph{Similar}, and \emph{Novel} scenes, it lifts force-closure counts from $4/12$, $5/12$, and $1/12$ to $12/12$.

\subsection{Efficiency Analysis}
\label{sec:exp_eff}

\begin{figure}[!t]
  \centering
  \includegraphics[width=\columnwidth]{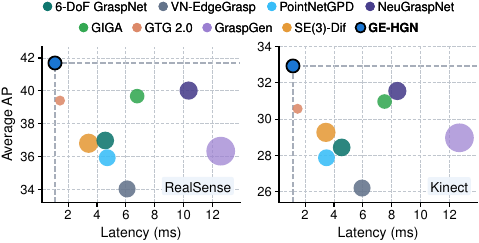}
  \caption{\textbf{Inference efficiency of representative estimators on GraspNet-1Billion.} Latency measures per-scene scoring of 200 poses on one RTX~5090 GPU, and bubble area scales logarithmically with parameter count.}
  \label{fig:efficiency}
\end{figure}

\parhead{Inference Efficiency.}
Across all estimators on GraspNet-1Billion, \textsc{GE-HGN} achieves the highest AP at the lowest inference latency (Figure~\ref{fig:efficiency}). It scores a scene in $1.09$/$1.16$\,ms on RealSense/Kinect with $0.53$M parameters. Compared with NeuGraspNet, it cuts latency by over $86\%$ and uses $4.4\times$ fewer parameters. Even the lighter GTG~2.0 ($0.11$M) runs slower at $1.44$/$1.48$\,ms.

\begin{figure}[!t]
  \centering
  \includegraphics[width=\columnwidth]{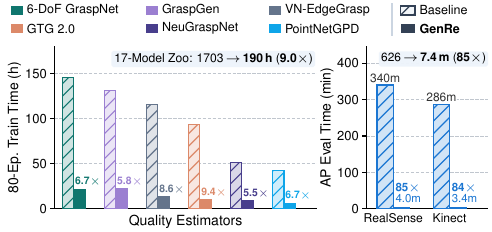}
  \caption{\textbf{Training and evaluation acceleration in \textsc{GenRe}.} \emph{Left:} 80-epoch training time versus standalone PyTorch \citep{paszke2019pytorch}. \emph{Right:} Evaluation time across RealSense and Kinect versus official \texttt{graspnetAPI} \citep{fang2020graspnet}. All runtimes are measured on one RTX~5090 workstation.}
  \label{fig:acceleration}
\end{figure}

\parhead{Framework Acceleration.}
\textsc{GenRe} accelerates multi-detector training and official AP evaluation over standard pipelines (Figure~\ref{fig:acceleration}). It speeds up representative baselines by $5.5\times$--$9.4\times$ and cuts 17-baseline training from $1{,}703$\,h to $190$\,h. Across both cameras, per-estimator AP evaluation speeds up by $85\times$, from $626$\,min to $7.4$\,min.

\subsection{Sensitivity and Robustness Analysis}
\label{sec:exp_sens_robust}

\begin{figure}[!t]
  \centering
  \includegraphics[width=\columnwidth]{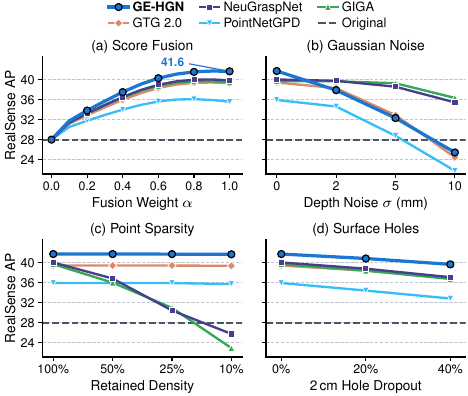}
  \caption{\textbf{Sensitivity and robustness on GraspNet-1Billion RealSense.} Average AP across 19 detectors versus (a) fusion weight $\alpha$, (b) Gaussian depth noise $\sigma$, (c) retained point density, and (d) localized $2$\,cm surface holes. Dashed lines mark \emph{Original} ($28.04$ AP).}
  \label{fig:sens_robust}
\end{figure}

\parhead{Score Fusion Sensitivity.}
On GraspNet-1Billion RealSense, \textsc{GE-HGN} leads all baselines across $\alpha \in (0, 1]$ and maintains high AP without original scores (Figure~\ref{fig:sens_robust}a). Its AP rises steadily with $\alpha$ and plateaus across $\alpha \in [0.8, 1.0]$. Under pure ranking ($\alpha = 1.0$), it retains $41.64$ AP, within $0.06$ AP of $\alpha = 0.9$. A high fusion weight keeps helpful priors while limiting miscalibrated scores. One fixed weight thus needs no per-detector tuning.

\parhead{Point-Cloud Robustness.}
\textsc{GE-HGN} is robust to point sparsity and surface holes, but sensitive to large depth noise (Figure~\ref{fig:sens_robust}b--d). Down to $10\%$ density, point and graph estimators stay nearly flat, whereas volumetric baselines fall below \emph{Original}. \textsc{GE-HGN} also leads every baseline by at least $+2.56$ AP under $40\%$ localized holes. Sparse or missing points leave volumetric grids incomplete, yet local neighborhoods preserve finger contacts. Conversely, under $5$ to $10$\,mm Gaussian noise, volumetric baselines retain high AP, while point and graph estimators drop below \emph{Original} at $10$\,mm. Voxel averaging smooths noise, but large depth errors distort local geometry.

\subsection{Real-World Results}
\label{sec:exp_real}

\begin{figure}[!t]
  \centering
  \begin{minipage}[t]{0.485\columnwidth}
    \centering
    \includegraphics[width=\linewidth]{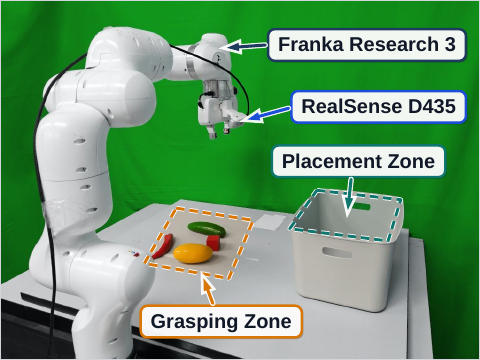}
  \end{minipage}\hfill
  \begin{minipage}[t]{0.485\columnwidth}
    \centering
    \includegraphics[width=\linewidth]{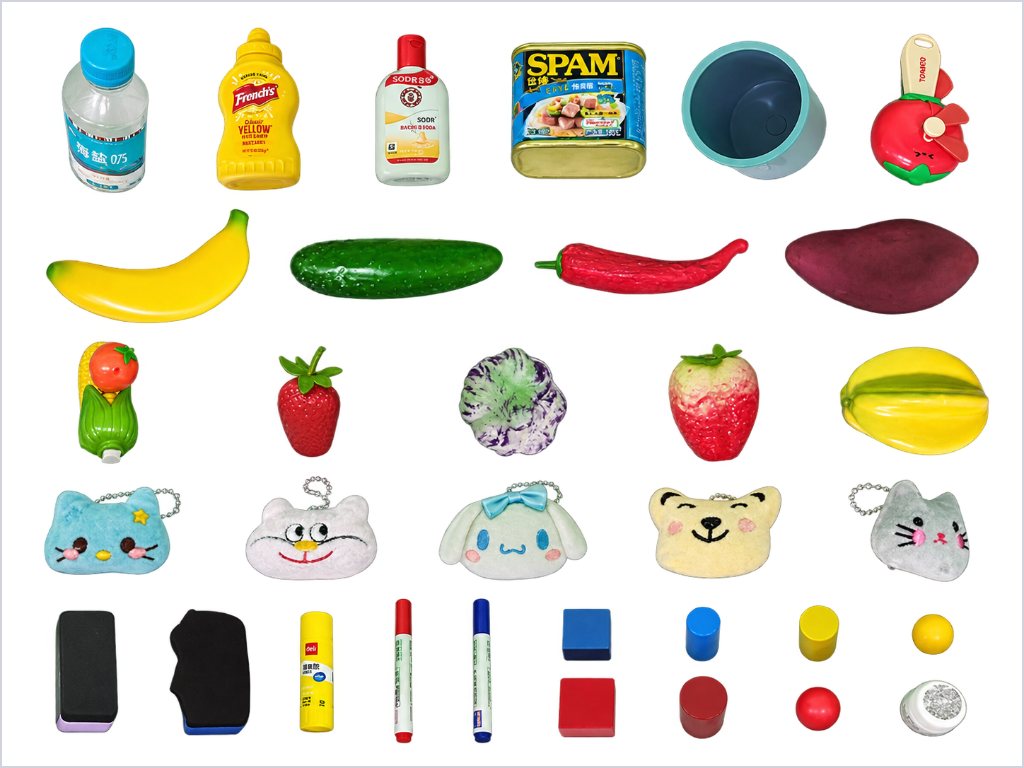}
  \end{minipage}\\[3pt]
  \includegraphics[width=\columnwidth]{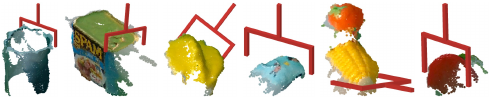}
  \caption{\textbf{Real-world setup and failures.} \emph{Top:} Franka Research~3, RealSense~D435, and 33 objects (Appendix~\ref{app:real_setup}). \emph{Bottom:} \textsc{GE-HGN} failures under surface holes, thin rims, and low friction.}
  \label{fig:realworld}
\end{figure}

\parhead{Platform and Protocol.}
Our real-world setup tests zero-shot deployment across detectors, object scales, and clutter (Figure~\ref{fig:realworld}). We compare zero-shot \textsc{GE-HGN} and GTG~2.0 (Section~\ref{sec:exp_zeroshot}) against \emph{Original} on EconomicGrasp, RNGNet, and unseen ZeroGrasp. Nine tabletop scenes equally cover small objects, separated layouts, and dense occluded clutter. Sequential clearing tracks grasp success rate (GSR) and scene completion rate (SCR).

\parhead{Grasping Performance.}
Zero-shot \textsc{GE-HGN} leads every detector at $93.3\%$/$97.7\%$ average GSR/SCR, up $+14.3\%$/$+13.2\%$ over \emph{Original} (Table~\ref{tab:realworld}). On unseen ZeroGrasp, GTG~2.0 degrades SCR from $81.4\%$ to $79.1\%$, whereas \textsc{GE-HGN} raises GSR/SCR to $89.1\%$/$95.3\%$. Dense clutter yields its largest GSR gain ($+17.3\%$), while small and separated scenes reach $100\%$ SCR.

\parhead{Failure Modes.}
Real-world failures fall into two regimes (Figure~\ref{fig:realworld}; Appendix~\ref{app:real_world}). Seven of nine are empty grasps on thin rims or small objects, and two are a lift slip and a transport drop on tapered produce. Because \textsc{GE-HGN} scores static local surface graphs, surface holes erase rear support and geometry alone cannot resolve low friction.

\begin{table}[!t]
  \caption{\textbf{Real-world grasping results across nine scenes.} Cells report GSR / SCR in $\%$, and $^*$ denotes an unseen detector.}
  \label{tab:realworld}
  \centering
  \footnotesize
  \renewcommand{\arraystretch}{1.04}
  \setlength{\tabcolsep}{1.3pt}
  \begin{tabularx}{\columnwidth}{lcccY}
    \toprule
    Estimator & EconomicGrasp & RNGNet & ZeroGrasp$^*$ & Average \\
    \midrule
    \emph{Original} & 75.6/79.1 & 85.1/93.0 & 76.1/81.4 & 79.0/84.5 \\
    + GTG 2.0 & 85.4/81.4 & 89.6/\textbf{100.0} & 79.1/79.1 & 84.8/86.8 \\
    \rowcolor{oursbg}+ \textsc{GE-HGN} & \textbf{93.3}/\textbf{97.7} & \textbf{97.7}/\textbf{100.0} & \textbf{89.1}/\textbf{95.3} & \textbf{93.3}/\textbf{97.7} \\
    \bottomrule
  \end{tabularx}
  \vskip -0.1in
\end{table}

\section{Related Work}
\label{sec:related}

\parhead{6-DoF Grasp Quality Estimation.}
Analytic approaches evaluate grasp quality via force-closure and antipodal contact metrics on 3D object models \citep{ferrari1992planning,mahler2017dexnet2,tenpas2018using,fang2020graspnet}. On single-view point clouds, end-to-end detectors jointly predict grasp poses and original scores from point features \citep{wang2021graspness,sundermeyer2021contactgraspnet,gou2021rgb,lu2022hybrid,ma2022scalebalanced,fang2023anygrasp,chen2023hggd,wu2024economic,chen2024rngnet,iwase2025zerograsp,du2026finegrasp} or volumetric and implicit fields \citep{breyer2020vgn,jiang2021giga,jauhri2024neugraspnet}. To decouple scoring from pose generation, sampling-and-evaluation methods train dedicated evaluators over local gripper-frame point clouds \citep{tenpas2017grasp,liang2019pointnetgpd,mousavian20196dof,zhao2021regnet,ma2024domainprior}. Generative methods similarly score poses via learned diffusion energy fields or point-cloud discriminators \citep{urain2023se3dif,murali2025graspgen,han2026graspgenx}. Complementary post-hoc approaches refine frozen-detector scores via pairwise ranking, collision prediction, completion uncertainty, or learned re-ranking \citep{kent2018pairwiseranking,wei2021gpr,taunyazov2024grace,duarte2025uncertainty,xie2024flexlog,yuan2026grare}.

\parhead{Graph Networks in 6-DoF Grasping.}
Building on dynamic point-cloud graph convolutions \citep{wang2019dgcnn}, recent 6-DoF grasping methods construct $k$-NN or multi-scale graphs to capture local surface context. For pose generation, spatial graph networks aggregate neighborhood and object-level relations across cluttered point clouds \citep{wu2020gpnet,alliegro2022l2g,lou2022g2n2,wang2023granet,graphgrasp2026,d2gnet2026}. To exploit 3D rotational symmetries, invariant and equivariant graph architectures encode relative geometry along local contact edges and neighborhoods \citep{deng2021vn,huang2023edge,hu2025orbitgrasp}. For quality estimation, graph-based methods further construct local graphs over inner and outer gripper-frame points to score poses in clutter \citep{moghadam2023gtg,moghadam2025gtg2}.

\section{Conclusion and Discussion}
\label{sec:conclusion}

We show that a single quality estimator generalizes across heterogeneous detectors. Rather than fitting specialist estimators to individual pose distributions, \textsc{GenRe} and \textsc{GE-HGN} pair detector-agnostic supervision with $C_2$-equivariant heterogeneous graphs to decouple scoring from detector biases. Because \textsc{GE-HGN} models local contact and collision geometry, zero-shot transfer strengthens with source diversity and applies to frozen parallel-jaw detectors. More broadly, decoupling scoring from pose generation turns quality estimation into a reusable geometric module for future detectors.

Post-hoc re-ranking cannot recover valid poses missed by frozen detectors, and local surface graphs degrade under severe depth noise (Section~\ref{sec:exp_sens_robust}) or heavy occlusion (Appendix~\ref{app:limitations}). Our supervision also targets static rigid objects. Future work can extend this paradigm to task-oriented, dynamic, deformable, and multi-fingered grasping.

\bibliography{references}

\begin{thebibliography}{67}
\providecommand{\natexlab}[1]{#1}
\providecommand{\url}[1]{\texttt{#1}}
\expandafter\ifx\csname urlstyle\endcsname\relax
  \providecommand{\doi}[1]{doi: #1}\else
  \providecommand{\doi}{doi: \begingroup \urlstyle{rm}\Url}\fi

\bibitem[Alliegro et~al.(2022)Alliegro, Rudorfer, Frattin, Leonardis, and Tommasi]{alliegro2022l2g}
Alliegro, A., Rudorfer, M., Frattin, F., Leonardis, A., and Tommasi, T.
\newblock End-to-end learning to grasp via sampling from object point clouds.
\newblock \emph{IEEE Robotics and Automation Letters}, 2022.

\bibitem[Back et~al.(2025)Back, Lee, Kim, Rho, Lee, Kang, Lee, Noh, Lee, Lee, and Lee]{back2025graspclutter6d}
Back, S., Lee, J., Kim, K., Rho, H., Lee, G., Kang, R., Lee, S., Noh, S., Lee, Y., Lee, T., and Lee, K.
\newblock {GraspClutter6D}: A large-scale real-world dataset for robust perception and grasping in cluttered scenes.
\newblock \emph{IEEE Robotics and Automation Letters}, 2025.

\bibitem[Bohg et~al.(2014)Bohg, Morales, Asfour, and Kragic]{bohg2014datadriven}
Bohg, J., Morales, A., Asfour, T., and Kragic, D.
\newblock Data-driven grasp synthesis---a survey.
\newblock \emph{IEEE Transactions on Robotics}, 2014.

\bibitem[Breyer et~al.(2021)Breyer, Chung, Ott, Siegwart, and Nieto]{breyer2020vgn}
Breyer, M., Chung, J.~J., Ott, L., Siegwart, R., and Nieto, J.
\newblock Volumetric grasping network: Real-time 6 {DOF} grasp detection in clutter.
\newblock In \emph{CoRL}, 2021.

\bibitem[Burges et~al.(2005)Burges, Shaked, Renshaw, Lazier, Deeds, Hamilton, and Hullender]{burges2005ranknet}
Burges, C., Shaked, T., Renshaw, E., Lazier, A., Deeds, M., Hamilton, N., and Hullender, G.
\newblock Learning to rank using gradient descent.
\newblock In \emph{ICML}, 2005.

\bibitem[Chen et~al.(2023)Chen, Tang, Xie, Yang, and Wang]{chen2023hggd}
Chen, S., Tang, W., Xie, P., Yang, W., and Wang, G.
\newblock Efficient heatmap-guided 6-{DoF} grasp detection in cluttered scenes.
\newblock \emph{IEEE Robotics and Automation Letters}, 2023.

\bibitem[Chen et~al.(2025)Chen, Xie, Tang, Hu, Dai, and Wang]{chen2024rngnet}
Chen, S., Xie, P., Tang, W., Hu, D., Dai, Y., and Wang, G.
\newblock Region-aware grasp framework with normalized grasp space for efficient 6-{DoF} grasping.
\newblock In \emph{CoRL}, 2025.

\bibitem[Ciocarlie et~al.(2014)Ciocarlie, Hsiao, Jones, Chitta, Rusu, and {\c S}ucan]{ciocarlie2014household}
Ciocarlie, M., Hsiao, K., Jones, E.~G., Chitta, S., Rusu, R.~B., and {\c S}ucan, I.~A.
\newblock Towards reliable grasping and manipulation in household environments.
\newblock In \emph{Experimental Robotics}. Springer, 2014.

\bibitem[Corso et~al.(2020)Corso, Cavalleri, Beaini, Li{\`o}, and Veli{\v{c}}kovi{\'c}]{corso2020pna}
Corso, G., Cavalleri, L., Beaini, D., Li{\`o}, P., and Veli{\v{c}}kovi{\'c}, P.
\newblock Principal neighbourhood aggregation for graph nets.
\newblock In \emph{NeurIPS}, 2020.

\bibitem[D'Avella et~al.(2024)D'Avella, Bianchi, Sundaram, Avizzano, Roa, and Tripicchio]{davella2024cepb}
D'Avella, S., Bianchi, M., Sundaram, A.~M., Avizzano, C.~A., Roa, M.~A., and Tripicchio, P.
\newblock The cluttered environment picking benchmark ({CEPB}) for advanced warehouse automation: Evaluating the perception, planning, control, and grasping of manipulation systems.
\newblock \emph{IEEE Robotics \& Automation Magazine}, 2024.

\bibitem[Deng et~al.(2021)Deng, Litany, Duan, Poulenard, Tagliasacchi, and Guibas]{deng2021vn}
Deng, C., Litany, O., Duan, Y., Poulenard, A., Tagliasacchi, A., and Guibas, L.~J.
\newblock Vector neurons: A general framework for {SO(3)}-equivariant networks.
\newblock In \emph{ICCV}, 2021.

\bibitem[Du et~al.(2026)Du, Zhao, Lin, Jin, Huang, and Su]{du2026finegrasp}
Du, Y., Zhao, M., Lin, T., Jin, Y., Huang, C., and Su, Z.
\newblock {FineGrasp}: Towards robust grasping for delicate objects.
\newblock In \emph{CVPR Workshops}, 2026.

\bibitem[Duarte et~al.(2025)Duarte, Mohammadi, Moreno, Del~Bue, and Santos-Victor]{duarte2025uncertainty}
Duarte, N.~F., Mohammadi, S.~S., Moreno, P., Del~Bue, A., and Santos-Victor, J.
\newblock Measuring uncertainty in shape completion to improve grasp quality.
\newblock In \emph{IROS}, 2025.

\bibitem[Fang et~al.(2020)Fang, Wang, Gou, and Lu]{fang2020graspnet}
Fang, H.-S., Wang, C., Gou, M., and Lu, C.
\newblock {GraspNet-1Billion}: A large-scale benchmark for general object grasping.
\newblock In \emph{CVPR}, 2020.

\bibitem[Fang et~al.(2023{\natexlab{a}})Fang, Gou, Wang, and Lu]{fang2023robust}
Fang, H.-S., Gou, M., Wang, C., and Lu, C.
\newblock Robust grasping across diverse sensor qualities: The {GraspNet-1Billion} dataset.
\newblock \emph{The International Journal of Robotics Research}, 2023{\natexlab{a}}.

\bibitem[Fang et~al.(2023{\natexlab{b}})Fang, Wang, Fang, Gou, Liu, Yan, Liu, Xie, and Lu]{fang2023anygrasp}
Fang, H.-S., Wang, C., Fang, H., Gou, M., Liu, J., Yan, H., Liu, W., Xie, Y., and Lu, C.
\newblock {AnyGrasp}: Robust and efficient grasp perception in spatial and temporal domains.
\newblock \emph{IEEE Transactions on Robotics}, 2023{\natexlab{b}}.

\bibitem[Ferrari \& Canny(1992)Ferrari and Canny]{ferrari1992planning}
Ferrari, C. and Canny, J.
\newblock Planning optimal grasps.
\newblock In \emph{ICRA}, 1992.

\bibitem[Gilmer et~al.(2017)Gilmer, Schoenholz, Riley, Vinyals, and Dahl]{gilmer2017neural}
Gilmer, J., Schoenholz, S.~S., Riley, P.~F., Vinyals, O., and Dahl, G.~E.
\newblock Neural message passing for quantum chemistry.
\newblock In \emph{ICML}, 2017.

\bibitem[Gou et~al.(2021)Gou, Fang, Zhu, Xu, Wang, and Lu]{gou2021rgb}
Gou, M., Fang, H.-S., Zhu, Z., Xu, S., Wang, C., and Lu, C.
\newblock {RGB} matters: Learning 7-{DoF} grasp poses on monocular {RGBD} images.
\newblock In \emph{ICRA}, 2021.

\bibitem[Han et~al.(2026)Han, Chao, Coumans, Eppner, Deng, Birchfield, and Murali]{han2026graspgenx}
Han, B., Chao, Y.-W., Coumans, E., Eppner, C., Deng, J., Birchfield, S., and Murali, A.
\newblock {GraspGen-X}: Cross-embodiment 6-{DOF} diffusion-based grasping.
\newblock In \emph{CVPR}, 2026.

\bibitem[Hu et~al.(2025)Hu, Zhu, Wang, Dong, Huang, Wang, Walters, and Platt]{hu2025orbitgrasp}
Hu, B., Zhu, X., Wang, D., Dong, Z., Huang, H., Wang, C., Walters, R., and Platt, R.
\newblock {OrbitGrasp}: {SE(3)}-equivariant grasp learning.
\newblock In \emph{CoRL}, 2025.

\bibitem[Hu et~al.(2020)Hu, Dong, Wang, and Sun]{hu2020hgt}
Hu, Z., Dong, Y., Wang, K., and Sun, Y.
\newblock Heterogeneous graph transformer.
\newblock In \emph{WWW}, 2020.

\bibitem[Huang et~al.(2023)Huang, Wang, Zhu, Walters, and Platt]{huang2023edge}
Huang, H., Wang, D., Zhu, X., Walters, R., and Platt, R.
\newblock Edge grasp network: A graph-based {SE(3)}-invariant approach to grasp detection.
\newblock In \emph{ICRA}, 2023.

\bibitem[Iwase et~al.(2025)Iwase, Irshad, Liu, Guizilini, Lee, Ikeda, Amma, Nishiwaki, Kitani, Ambrus, and Zakharov]{iwase2025zerograsp}
Iwase, S., Irshad, M.~Z., Liu, K., Guizilini, V., Lee, R., Ikeda, T., Amma, A., Nishiwaki, K., Kitani, K., Ambrus, R., and Zakharov, S.
\newblock {ZeroGrasp}: Zero-shot shape reconstruction enabled robotic grasping.
\newblock In \emph{CVPR}, 2025.

\bibitem[Jauhri et~al.(2024)Jauhri, Lunawat, and Chalvatzaki]{jauhri2024neugraspnet}
Jauhri, S., Lunawat, I., and Chalvatzaki, G.
\newblock Learning any-view {6DoF} robotic grasping in cluttered scenes via neural surface rendering.
\newblock In \emph{RSS}, 2024.

\bibitem[Jiang et~al.(2021)Jiang, Zhu, Svetlik, Fang, and Zhu]{jiang2021giga}
Jiang, Z., Zhu, Y., Svetlik, M., Fang, K., and Zhu, Y.
\newblock Synergies between affordance and geometry: 6-{DoF} grasp detection via implicit representations.
\newblock In \emph{RSS}, 2021.

\bibitem[Kent \& Toris(2018)Kent and Toris]{kent2018pairwiseranking}
Kent, C. and Toris, R.
\newblock Adaptive autonomous grasp selection via pairwise ranking.
\newblock In \emph{IROS}, 2018.

\bibitem[Kleeberger et~al.(2020)Kleeberger, Bormann, Kraus, and Huber]{kleeberger2020survey}
Kleeberger, K., Bormann, R., Kraus, W., and Huber, M.~F.
\newblock A survey on learning-based robotic grasping.
\newblock \emph{Current Robotics Reports}, 2020.

\bibitem[Liang et~al.(2019)Liang, Ma, Li, G\"{o}rner, Tang, Fang, Sun, and Zhang]{liang2019pointnetgpd}
Liang, H., Ma, X., Li, S., G\"{o}rner, M., Tang, S., Fang, B., Sun, F., and Zhang, J.
\newblock {PointNetGPD}: Detecting grasp configurations from point sets.
\newblock In \emph{ICRA}, 2019.

\bibitem[Lopez-Paz et~al.(2016)Lopez-Paz, Bottou, Sch{\"o}lkopf, and Vapnik]{lopezpaz2016unifying}
Lopez-Paz, D., Bottou, L., Sch{\"o}lkopf, B., and Vapnik, V.
\newblock Unifying distillation and privileged information.
\newblock In \emph{ICLR}, 2016.

\bibitem[Loshchilov \& Hutter(2019)Loshchilov and Hutter]{loshchilov2019adamw}
Loshchilov, I. and Hutter, F.
\newblock Decoupled weight decay regularization.
\newblock In \emph{ICLR}, 2019.

\bibitem[Lou et~al.(2022)Lou, Yang, and Choi]{lou2022g2n2}
Lou, X., Yang, Y., and Choi, C.
\newblock Learning object relations with graph neural networks for target-driven grasping in dense clutter.
\newblock In \emph{ICRA}, 2022.

\bibitem[Lu et~al.(2022)Lu, Deng, Wang, Zhi, Li, and Wang]{lu2022hybrid}
Lu, Y., Deng, B., Wang, Z., Zhi, P., Li, Y., and Wang, S.
\newblock Hybrid physical metric for 6-{DoF} grasp pose detection.
\newblock In \emph{ICRA}, 2022.

\bibitem[Lundell et~al.(2019)Lundell, Verdoja, and Kyrki]{lundell2019robust}
Lundell, J., Verdoja, F., and Kyrki, V.
\newblock Robust grasp planning over uncertain shape completions.
\newblock In \emph{IROS}, 2019.

\bibitem[Ma \& Huang(2023)Ma and Huang]{ma2022scalebalanced}
Ma, H. and Huang, D.
\newblock Towards scale balanced 6-{DoF} grasp detection in cluttered scenes.
\newblock In \emph{CoRL}, 2023.

\bibitem[Ma et~al.(2024)Ma, Shi, Gao, and Huang]{ma2024domainprior}
Ma, H., Shi, M., Gao, B., and Huang, D.
\newblock Generalizing {6-DoF} grasp detection via domain prior knowledge.
\newblock In \emph{CVPR}, 2024.

\bibitem[Mahler et~al.(2017)Mahler, Liang, Niyaz, Laskey, Doan, Liu, Aparicio, and Goldberg]{mahler2017dexnet2}
Mahler, J., Liang, J., Niyaz, S., Laskey, M., Doan, R., Liu, X., Aparicio, J., and Goldberg, K.
\newblock {Dex-Net 2.0}: Deep learning to plan robust grasps with synthetic point clouds and analytic grasp metrics.
\newblock In \emph{RSS}, 2017.

\bibitem[Mahler et~al.(2019)Mahler, Matl, Satish, Danielczuk, DeRose, McKinley, and Goldberg]{mahler2019learning}
Mahler, J., Matl, M., Satish, V., Danielczuk, M., DeRose, B., McKinley, S., and Goldberg, K.
\newblock Learning ambidextrous robot grasping policies.
\newblock \emph{Science Robotics}, 2019.

\bibitem[Moghadam et~al.(2023)Moghadam, Masouleh, and Kalhor]{moghadam2023gtg}
Moghadam, A.~R., Masouleh, M.~T., and Kalhor, A.
\newblock Grasp the graph ({GtG}): A super light graph-{RL} framework for robotic grasping.
\newblock In \emph{ICRoM}, 2023.

\bibitem[Moghadam et~al.(2025)Moghadam, Rastegari, Masouleh, and Kalhor]{moghadam2025gtg2}
Moghadam, A.~R., Rastegari, S., Masouleh, M.~T., and Kalhor, A.
\newblock Grasp the graph ({GtG}) 2.0: Ensemble of graph neural networks for high-precision grasp pose detection in clutter.
\newblock \emph{arXiv preprint arXiv:2505.02664}, 2025.

\bibitem[Mousavian et~al.(2019)Mousavian, Eppner, and Fox]{mousavian20196dof}
Mousavian, A., Eppner, C., and Fox, D.
\newblock 6-{DOF} {GraspNet}: Variational grasp generation for object manipulation.
\newblock In \emph{ICCV}, 2019.

\bibitem[Murali et~al.(2026)Murali, Sundaralingam, Chao, Yuan, Yamada, Carlson, Ramos, Birchfield, Fox, and Eppner]{murali2025graspgen}
Murali, A., Sundaralingam, B., Chao, Y.-W., Yuan, W., Yamada, J., Carlson, M., Ramos, F., Birchfield, S., Fox, D., and Eppner, C.
\newblock {GraspGen}: A diffusion-based framework for 6-{DOF} grasping with on-generator training.
\newblock In \emph{ICRA}, 2026.

\bibitem[Newbury et~al.(2023)Newbury, Gu, Chumbley, Mousavian, Eppner, Leitner, Bohg, Morales, Asfour, Kragic, Fox, and Cosgun]{newbury2023deep}
Newbury, R., Gu, M., Chumbley, L., Mousavian, A., Eppner, C., Leitner, J., Bohg, J., Morales, A., Asfour, T., Kragic, D., Fox, D., and Cosgun, A.
\newblock Deep learning approaches to grasp synthesis: A review.
\newblock \emph{IEEE Transactions on Robotics}, 2023.

\bibitem[Nguyen(1988)]{nguyen1988constructing}
Nguyen, V.-D.
\newblock Constructing force-closure grasps.
\newblock \emph{The International Journal of Robotics Research}, 1988.

\bibitem[Paszke et~al.(2019)Paszke, Gross, Massa, Lerer, Bradbury, Chanan, Killeen, Lin, Gimelshein, Antiga, Desmaison, K{\"o}pf, Yang, DeVito, Raison, Tejani, Chilamkurthy, Steiner, Fang, Bai, and Chintala]{paszke2019pytorch}
Paszke, A., Gross, S., Massa, F., Lerer, A., Bradbury, J., Chanan, G., Killeen, T., Lin, Z., Gimelshein, N., Antiga, L., Desmaison, A., K{\"o}pf, A., Yang, E., DeVito, Z., Raison, M., Tejani, A., Chilamkurthy, S., Steiner, B., Fang, L., Bai, J., and Chintala, S.
\newblock {PyTorch}: An imperative style, high-performance deep learning library.
\newblock In \emph{NeurIPS}, 2019.

\bibitem[Quan et~al.(2026)Quan, Wang, Zhang, and Wang]{d2gnet2026}
Quan, M., Wang, X., Zhang, J., and Wang, W.
\newblock {D2GNet}: Efficient 6-{DoF} grasp detection in cluttered scenes via density-aware dual-dimensional graph networks.
\newblock \emph{Journal of Field Robotics}, 2026.

\bibitem[Roa \& Su{\'a}rez(2015)Roa and Su{\'a}rez]{roa2015grasp}
Roa, M.~A. and Su{\'a}rez, R.
\newblock Grasp quality measures: Review and performance.
\newblock \emph{Autonomous Robots}, 2015.

\bibitem[Satorras et~al.(2021)Satorras, Hoogeboom, and Welling]{satorras2021egnn}
Satorras, V.~G., Hoogeboom, E., and Welling, M.
\newblock {E(n)} equivariant graph neural networks.
\newblock In \emph{ICML}, 2021.

\bibitem[Sundermeyer et~al.(2021)Sundermeyer, Mousavian, Triebel, and Fox]{sundermeyer2021contactgraspnet}
Sundermeyer, M., Mousavian, A., Triebel, R., and Fox, D.
\newblock {Contact-GraspNet}: Efficient 6-{DoF} grasp generation in cluttered scenes.
\newblock In \emph{ICRA}, 2021.

\bibitem[Taunyazov et~al.(2024)Taunyazov, Lin, and Soh]{taunyazov2024grace}
Taunyazov, T., Lin, K., and Soh, H.
\newblock {GRaCE}: Balancing multiple criteria to achieve stable, collision-free, and functional grasps.
\newblock In \emph{RSS}, 2024.

\bibitem[ten Pas \& Platt(2018)ten Pas and Platt]{tenpas2018using}
ten Pas, A. and Platt, R.
\newblock Using geometry to detect grasp poses in {3D} point clouds.
\newblock In \emph{Robotics Research}. Springer, 2018.

\bibitem[ten Pas et~al.(2017)ten Pas, Gualtieri, Saenko, and Platt]{tenpas2017grasp}
ten Pas, A., Gualtieri, M., Saenko, K., and Platt, R.
\newblock Grasp pose detection in point clouds.
\newblock \emph{The International Journal of Robotics Research}, 2017.

\bibitem[Urain et~al.(2023)Urain, Funk, Peters, and Chalvatzaki]{urain2023se3dif}
Urain, J., Funk, N., Peters, J., and Chalvatzaki, G.
\newblock {SE(3)-DiffusionFields}: Learning smooth cost functions for joint grasp and motion optimization through diffusion.
\newblock In \emph{ICRA}, 2023.

\bibitem[Varley et~al.(2017)Varley, DeChant, Richardson, Ruales, and Allen]{varley2017shape}
Varley, J., DeChant, C., Richardson, A., Ruales, J., and Allen, P.
\newblock Shape completion enabled robotic grasping.
\newblock In \emph{IROS}, 2017.

\bibitem[Vaswani et~al.(2017)Vaswani, Shazeer, Parmar, Uszkoreit, Jones, Gomez, Kaiser, and Polosukhin]{vaswani2017attention}
Vaswani, A., Shazeer, N., Parmar, N., Uszkoreit, J., Jones, L., Gomez, A.~N., Kaiser, L., and Polosukhin, I.
\newblock Attention is all you need.
\newblock In \emph{NeurIPS}, 2017.

\bibitem[Wang et~al.(2021)Wang, Fang, Gou, Fang, Gao, and Lu]{wang2021graspness}
Wang, C., Fang, H.-S., Gou, M., Fang, H., Gao, J., and Lu, C.
\newblock Graspness discovery in clutters for fast and accurate grasp detection.
\newblock In \emph{ICCV}, 2021.

\bibitem[Wang et~al.(2023)Wang, Niu, and Zhuang]{wang2023granet}
Wang, H., Niu, W., and Zhuang, C.
\newblock {GraNet}: A multi-level graph network for 6-{DoF} grasp pose generation in cluttered scenes.
\newblock In \emph{IROS}, 2023.

\bibitem[Wang et~al.(2019)Wang, Sun, Liu, Sarma, Bronstein, and Solomon]{wang2019dgcnn}
Wang, Y., Sun, Y., Liu, Z., Sarma, S.~E., Bronstein, M.~M., and Solomon, J.~M.
\newblock Dynamic graph {CNN} for learning on point clouds.
\newblock \emph{ACM Transactions on Graphics}, 2019.

\bibitem[Wei et~al.(2021)Wei, Luo, Li, Xu, Zhong, Li, and Wang]{wei2021gpr}
Wei, W., Luo, Y., Li, F., Xu, G., Zhong, J., Li, W., and Wang, P.
\newblock {GPR}: Grasp pose refinement network for cluttered scenes.
\newblock In \emph{ICRA}, 2021.

\bibitem[Wu et~al.(2020)Wu, Chen, Cao, Zhang, Tai, Sun, and Jia]{wu2020gpnet}
Wu, C., Chen, J., Cao, Q., Zhang, J., Tai, Y., Sun, L., and Jia, K.
\newblock Grasp proposal networks: An end-to-end solution for visual learning of robotic grasps.
\newblock In \emph{NeurIPS}, 2020.

\bibitem[Wu et~al.(2025)Wu, Cai, Jiang, Zheng, Wei, and Zheng]{wu2024economic}
Wu, X.-M., Cai, J.-F., Jiang, J.-J., Zheng, D., Wei, Y.-L., and Zheng, W.-S.
\newblock An economic framework for 6-{DoF} grasp detection.
\newblock In \emph{ECCV}, 2025.

\bibitem[Xie et~al.(2026)Xie, Chen, Tang, Yang, and Wang]{xie2024flexlog}
Xie, P., Chen, S., Tang, W., Yang, K., and Wang, G.
\newblock Rethinking 6-{DoF} grasp detection: A flexible framework for high-quality grasping.
\newblock \emph{Pattern Recognition}, 2026.

\bibitem[Yu et~al.(2026)Yu, Zhai, and Xia]{graphgrasp2026}
Yu, S., Zhai, D.-H., and Xia, Y.
\newblock Graphgrasp: Lightweight and efficient graph-guided 6-{DoF} robotic grasp pose estimation network.
\newblock In \emph{AAAI}, 2026.

\bibitem[Yuan et~al.(2026)Yuan, Zhao, Lv, Xu, Li, Deng, and Chen]{yuan2026grare}
Yuan, J., Zhao, Y., Lv, Y., Xu, C., Li, S., Deng, C., and Chen, S.
\newblock {GraRe}: Grasp candidate re-ranking for frozen 6-{DoF} grasp detectors.
\newblock \emph{arXiv preprint arXiv:2608.00946}, 2026.

\bibitem[Zaheer et~al.(2017)Zaheer, Kottur, Ravanbakhsh, P{\'o}czos, Salakhutdinov, and Smola]{zaheer2017deepsets}
Zaheer, M., Kottur, S., Ravanbakhsh, S., P{\'o}czos, B., Salakhutdinov, R., and Smola, A.~J.
\newblock Deep sets.
\newblock In \emph{NeurIPS}, 2017.

\bibitem[Zhao et~al.(2021)Zhao, Zhang, Lan, Wang, Tian, and Zheng]{zhao2021regnet}
Zhao, B., Zhang, H., Lan, X., Wang, H., Tian, Z., and Zheng, N.
\newblock {REGNet}: {REgion}-based grasp network for end-to-end grasp detection in point clouds.
\newblock In \emph{ICRA}, 2021.

\bibitem[Zhu et~al.(2022)Zhu, Wang, Biza, Su, Walters, and Platt]{zhu2022sample}
Zhu, X., Wang, D., Biza, O., Su, G., Walters, R., and Platt, R.
\newblock Sample efficient grasp learning using equivariant models.
\newblock In \emph{RSS}, 2022.

\end{thebibliography}
\bibliographystyle{preprint}

%%%%%%%%%%%%%%%%%%%%%%%%%%%%%%%%%%%%%%%%%%%%%%%%%%%%%%%%%%%%%%%%%%%%%%%%%%%%%%%
% APPENDIX
%%%%%%%%%%%%%%%%%%%%%%%%%%%%%%%%%%%%%%%%%%%%%%%%%%%%%%%%%%%%%%%%%%%%%%%%%%%%%%%
%%%%%%%%%%%%%%%%%%%%%%%%%%%%%%%%%%%%%%%%%%%%%%%%%%%%%%%%%%%%%%%%%%%%%%%%%%%%%%%
% APPENDIX
%%%%%%%%%%%%%%%%%%%%%%%%%%%%%%%%%%%%%%%%%%%%%%%%%%%%%%%%%%%%%%%%%%%%%%%%%%%%%%%
\newpage
\appendix
\onecolumn

% Balanced single-column appendix float layout (prevents stretched float pages & half-empty gaps)
\makeatletter
\setlength{\@fptop}{0pt}
\setlength{\@fpsep}{12pt}
\setlength{\@fpbot}{0pt plus 1fil}
\makeatother
\renewcommand{\topfraction}{0.92}
\renewcommand{\bottomfraction}{0.85}
\renewcommand{\textfraction}{0.07}
\renewcommand{\floatpagefraction}{0.80}
\setlength{\textfloatsep}{12pt plus 2pt minus 2pt}
\setlength{\floatsep}{10pt plus 2pt minus 2pt}
\setlength{\intextsep}{10pt plus 2pt minus 2pt}

\definecolor{appicon}{HTML}{1E3A8A}
\newcommand{\appitem}[2]{\item[\textcolor{appicon}{\small$\blacktriangleright$}] \textbf{Appendix~\ref{#1} (#2).}}

\begin{center}
  {\Large\bfseries Towards Generalist 6-DoF Grasp Quality Estimation\\via Equivariant Heterogeneous Graph Networks\par}\vspace{5pt}
  {\large\itshape Supplementary Material\par}
\end{center}
\vspace{2pt}

\section*{Overview}
\label{app:overview}

\begin{itemize}\setlength{\itemsep}{2.5pt}\setlength{\parskip}{0pt}
  \appitem{app:proof}{Exact $C_2$ Equivariance} Algebraic proof of $C_2$ invariance and empirical rotation consistency across baselines.
  \appitem{app:details}{Benchmark and Implementation Details} 19-detector catalog, supervision and normalization rules, 18 baseline adaptations, \textsc{GE-HGN} equations, hyperparameters, and splits.
  \appitem{app:full_bench}{Complete Benchmark Results} Figure~\ref{fig:teaser} paradigm evaluation, full 18-baseline comparison, multi-seed stability, and 35-suite per-detector AP.
  \appitem{app:real_world}{Real-World Deployment} Hardware setup, nine-scene clearing protocol, per-category results, and failure breakdown.
  \appitem{app:limitations}{Limitations and Failure Modes} Single-view geometric limitations and paired qualitative failure cases.
\end{itemize}

\section{Exact $C_2$ Equivariance: Proof and Empirical Verification}
\label{app:proof}

\subsection{Algebraic Proof of Exact $C_2$ Invariance}

For clarity, we omit the pose index $i$ and let $g = (\mathbf{R}, \mathbf{t}, w, d)$ denote a canonical parallel-jaw grasp pose with orientation $\mathbf{R} \in \mathrm{SO}(3)$, translation $\mathbf{t} \in \mathbb{R}^3$, width $w > 0$, and depth $d > 0$. In the local gripper frame, $+x$ is the approach axis, $y$ is the closing axis, and $z$ is the binormal axis. Let $R_x(\pi) = \mathrm{diag}(1, -1, -1) \in \mathrm{SO}(3)$ denote the $C_2$ ($\pi$-rotation) around $+x$. Applying $R_x(\pi)$ produces the physically identical pose $g' = (\mathbf{R} R_x(\pi), \mathbf{t}, w, d)$ with unchanged $w$, $d$, and $\|\mathbf{t}\|_2$. In this frame, the camera origin is $\mathbf{o} = -\mathbf{R}^\top\mathbf{t}$ with unit viewing vector $\mathbf{v} = \mathbf{o}/\|\mathbf{o}\|_2 = (v_x, v_y, v_z)^\top$. For any point $\mathbf{q}_u \in \mathcal{P} \subset \mathbb{R}^3$, its local coordinate $\mathbf{x}_u = \mathbf{R}^\top(\mathbf{q}_u - \mathbf{t}) = (x_u, y_u, z_u)^\top$ and camera ray $\mathbf{r}_u = \mathbf{o} - \mathbf{x}_u$ transform via
\begin{equation}
  \label{eq:c2_action}
  \mathbf{x}_u' = R_x(\pi)\mathbf{x}_u = (x_u, -y_u, -z_u)^\top, \qquad
  \mathbf{v}' = R_x(\pi)\mathbf{v} = (v_x, -v_y, -v_z)^\top, \qquad
  \mathbf{r}_u' = R_x(\pi)\mathbf{r}_u.
\end{equation}

\begin{proposition}[Exact Parallel-Jaw $C_2$ Invariance of {\normalfont\textsc{GE-HGN}}]
  \label{prop:c2_inv}
  Let $\mathcal{P} \subset \mathbb{R}^3$ be a single-view point cloud pre-voxelized in the fixed camera frame with $\mathbf{0} \notin \mathcal{P}$, and let $g = (\mathbf{R}, \mathbf{t}, w, d)$ be any parallel-jaw grasp pose with $\mathbf{t} \neq \mathbf{0}$. Under deterministic inference in exact arithmetic, the part embeddings $\{\mathbf{p}_{\mathrm{L}}, \mathbf{p}_{\mathrm{R}}, \mathbf{p}_{\mathrm{P}}, \mathbf{p}_{\mathrm{C}}\}$ of {\normalfont\textsc{GE-HGN}} transform equivariantly under $R_x(\pi)$ by swapping $\mathrm{L} \leftrightarrow \mathrm{R}$:
  \begin{equation}
    \label{eq:part_equiv}
    (\mathbf{p}_{\mathrm{L}}', \mathbf{p}_{\mathrm{R}}', \mathbf{p}_{\mathrm{P}}', \mathbf{p}_{\mathrm{C}}')
    = (\mathbf{p}_{\mathrm{R}}, \mathbf{p}_{\mathrm{L}}, \mathbf{p}_{\mathrm{P}}, \mathbf{p}_{\mathrm{C}}).
  \end{equation}
  Consequently, the readout embedding $\mathbf{z}$, auxiliary classification logits, and predicted quality score are strictly $C_2$-invariant: $f_\theta(g', \mathcal{P}) = f_\theta(g, \mathcal{P})$.
\end{proposition}

\begin{proof}
We verify each forward stage of \textsc{GE-HGN} in Section~\ref{sec:gehgn} under the action of $R_x(\pi)$.

\parhead{1. Local Crop, Subsampling, and $k$-NN Graph.}
Voxel downsampling operates once on $\mathcal{P}$ in the camera frame before cropping and yields a pose-independent ordered set $\bar{\mathcal{P}}$. Because the inner and outer gripper boxes are axis-aligned and symmetric in $(y, z)$, Eq.~\eqref{eq:c2_action} selects identical inner and outer subsets of $\bar{\mathcal{P}}$ in identical scene-index order. When either subset exceeds its point budget, farthest-point sampling seeds at the maximum-norm point relative to the $x$-axis rear origin and breaks ties by ascending index. Since $R_x(\pi)$ is an isometry that fixes the $x$-axis, point norms and pairwise distances $\|\mathbf{x}_u' - \mathbf{x}_v'\|_2 = \|\mathbf{x}_u - \mathbf{x}_v\|_2$ stay invariant. Thus $g$ and $g'$ yield identical ordered surface nodes $\mathcal{V}$, region indicators, and cutoff-truncated $k$-NN neighborhoods $\mathcal{N}'(u) = \mathcal{N}(u)$ under smallest-index tie-breaking. If both crops are empty, a single zero-feature dummy node is inserted at $\mathbf{0}$ and stays fixed because $R_x(\pi)\mathbf{0} = \mathbf{0}$.

\parhead{2. Equivariant Surface Normals.}
For each surface node $u \in \mathcal{V}$, the local PCA covariance over its nearest neighbors transforms as $\Sigma_u' = R_x(\pi)\Sigma_u R_x(\pi)^\top$ and retains the same eigenvalues $\lambda_1 \le \lambda_2 \le \lambda_3$. When $\lambda_1 < \lambda_2$, the matrix $M_u = \Sigma_u - \lambda_1\mathbf{I}$ has rank $2$, and its three row cross-products span the unique minimal eigenspace. Since $R_x(\pi) \in \mathrm{SO}(3)$ preserves cross-products, each row cross-product of $M_u' = R_x(\pi)M_u R_x(\pi)$ changes only by $\pm R_x(\pi)$ with identical norm. Selecting the maximum-norm pair with smallest-index tie-breaking gives an unoriented unit normal $\tilde{\mathbf{n}}_u' = \pm R_x(\pi)\tilde{\mathbf{n}}_u$. When $\mathcal{N}(u) = \emptyset$ or $\lambda_1 = \lambda_2$, including isotropic $\Sigma_u = \lambda\mathbf{I}$ or rank-$1$ neighborhoods, all row cross-products vanish. The estimator then falls back to $\mathbf{e}_x = (1, 0, 0)^\top$ because $R_x(\pi)\mathbf{e}_x = \mathbf{e}_x$. Finally, orienting $\tilde{\mathbf{n}}_u$ toward $\mathbf{r}_u$ flips its sign whenever $\tilde{\mathbf{n}}_u^\top \mathbf{r}_u < 0$, and breaks $\tilde{\mathbf{n}}_u^\top \mathbf{r}_u = 0$ ties by aligning the dominant entry of $\mathbf{R}\tilde{\mathbf{n}}_u$ to be positive. Because $\tilde{\mathbf{n}}_u'^\top \mathbf{r}_u' = \pm \tilde{\mathbf{n}}_u^\top \mathbf{r}_u$ and $\mathbf{R}'\tilde{\mathbf{n}}_u' = \pm \mathbf{R}\tilde{\mathbf{n}}_u$ share the same sign factor, this step removes the sign ambiguity and guarantees $\mathbf{n}_u' = R_x(\pi)\mathbf{n}_u = (n_{u,x}, -n_{u,y}, -n_{u,z})^\top$.

\parhead{3. Surface Node and Edge Features.}
Let $\hat{\mathbf{r}}_u = \mathbf{r}_u / \|\mathbf{r}_u\|_2$ denote the unit camera ray. Under Eq.~\eqref{eq:c2_action}, signed box distances to the left and right fingers swap ($d_{\mathrm{L}}' = d_{\mathrm{R}}$ and $d_{\mathrm{R}}' = d_{\mathrm{L}}$), whereas distances to the palm and closing center stay invariant ($d_{\mathrm{P}}' = d_{\mathrm{P}}$ and $d_{\mathrm{C}}' = d_{\mathrm{C}}$). Every entry of the initial surface feature $\mathbf{h}_u^{(0)}$ is built from $C_2$-invariant primitives: $(x_u, |y_u|, |z_u|)$, normalized box coordinates, sorted finger signed distances $\min(d_{\mathrm{L}}, d_{\mathrm{R}})$ and $\max(d_{\mathrm{L}}, d_{\mathrm{R}})$, $(d_{\mathrm{P}}, d_{\mathrm{C}})$, collision and inner/outer indicators, quadratic sign products $(y_u v_y, z_u v_z, y_u n_{u,y})$, $n_{u,x}$, and $\mathbf{n}_u^\top \hat{\mathbf{r}}_u$. Likewise, for $\boldsymbol{\delta}_{uv} = (\Delta x_{uv}, \Delta y_{uv}, \Delta z_{uv})^\top = \mathbf{x}_v - \mathbf{x}_u$ and $\hat{\boldsymbol{\delta}}_{uv} = \boldsymbol{\delta}_{uv}/\|\boldsymbol{\delta}_{uv}\|_2$, every entry of the $k$-NN edge feature $\mathbf{e}_{uv}$ uses only $\Delta x_{uv}$, $\|\boldsymbol{\delta}_{uv}\|_2$, quadratic products $(y_u \Delta y_{uv}, z_u \Delta z_{uv}, y_u y_v)$, equivariant inner products $(\mathbf{n}_u^\top \mathbf{n}_v, \mathbf{n}_u^\top \hat{\boldsymbol{\delta}}_{uv}, \mathbf{n}_v^\top \hat{\boldsymbol{\delta}}_{uv})$, and inner-region indicators. Since negating both factors leaves each quadratic product unchanged and $R_x(\pi)$ preserves inner products, $\mathbf{h}_u^{(0)\prime} = \mathbf{h}_u^{(0)}$ and $\mathbf{e}_{uv}' = \mathbf{e}_{uv}$ hold for all $u, v \in \mathcal{V}$.

\parhead{4. Surface Message Passing.}
At layer $l = 0$, every initial surface feature $\mathbf{h}_u^{(0)}$, edge feature $\mathbf{e}_{uv}$, and $k$-NN neighborhood $\mathcal{N}(u)$ is strictly invariant under $R_x(\pi)$. Each layer in Eq.~\eqref{eq:surface_mp} computes edge-gated messages $\mathbf{m}_{uv}^{(l)}$ solely from $(\mathbf{h}_u^{(l)}, \mathbf{h}_v^{(l)}, \mathbf{e}_{uv})$ and aggregates them over $\mathcal{N}(u)$ with mean and max pooling. For any isolated node with $\mathcal{N}(u) = \emptyset$, both masked mean and masked max aggregations evaluate deterministically to $\mathbf{0}$. The residual update MLP $\phi$ applies identical deterministic weights to every surface node without pose-dependent terms. Induction over $l = 0, \dots, L-1$ therefore yields $\mathbf{h}_u^{(L)\prime} = \mathbf{h}_u^{(L)}$ for every surface node $u \in \mathcal{V}$.

\parhead{5. Equivariant Part Attention and Symmetric Part Readout.}
For the four part nodes $\{\mathrm{L}, \mathrm{R}, \mathrm{P}, \mathrm{C}\}$, let $c_{\mathrm{in}} = \log(1 + n_{\mathrm{in}})/5$ denote the zero-safe log inner-point count. Likewise, $c_{\mathrm{L}} = \log(1 + n_{\mathrm{L}})/5$ and $c_{\mathrm{R}} = \log(1 + n_{\mathrm{R}})/5$ count inner points on $y < 0$ and $y > 0$, with $y = 0$ points split by $0.5$ per side. Under Eq.~\eqref{eq:c2_action}, $c_{\mathrm{L}}' = c_{\mathrm{R}}$ and $c_{\mathrm{R}}' = c_{\mathrm{L}}$ while $v_y' = -v_y$. Each initial part embedding $\mathbf{p}_m^{(0)}$ combines invariant scalars $(w, d, v_x, |v_z|, \|\mathbf{t}\|_2, c_{\mathrm{in}})$ with $(-v_y, c_{\mathrm{L}}, c_{\mathrm{R}})$ for $\mathrm{L}$, $(+v_y, c_{\mathrm{R}}, c_{\mathrm{L}})$ for $\mathrm{R}$, and $(|v_y|, c_{\mathrm{L}} + c_{\mathrm{R}}, |c_{\mathrm{L}} - c_{\mathrm{R}}|)$ for $\mathrm{P}$ and $\mathrm{C}$. Likewise, each part-to-surface relative vector $\boldsymbol{\rho}_{um}$ pairs invariant $(x_u, |z_u|)$ and the inner indicator with $(-y_u - w/2, d_{\mathrm{L}}, -n_{u,y})$ for $\mathrm{L}$, $(+y_u - w/2, d_{\mathrm{R}}, +n_{u,y})$ for $\mathrm{R}$, and $(|y_u|, d_m, n_{u,x})$ for $m \in \{\mathrm{P}, \mathrm{C}\}$. Because $\mathrm{L}$ and $\mathrm{R}$ share the same input projection and part-type embedding, these inputs satisfy
\begin{equation}
  \label{eq:part_input_equiv}
  (\mathbf{p}_{\mathrm{L}}^{(0)\prime}, \mathbf{p}_{\mathrm{R}}^{(0)\prime}, \mathbf{p}_{\mathrm{P}}^{(0)\prime}, \mathbf{p}_{\mathrm{C}}^{(0)\prime})
  = (\mathbf{p}_{\mathrm{R}}^{(0)}, \mathbf{p}_{\mathrm{L}}^{(0)}, \mathbf{p}_{\mathrm{P}}^{(0)}, \mathbf{p}_{\mathrm{C}}^{(0)}), \qquad
  (\boldsymbol{\rho}_{u,\mathrm{L}}', \boldsymbol{\rho}_{u,\mathrm{R}}', \boldsymbol{\rho}_{u,\mathrm{P}}', \boldsymbol{\rho}_{u,\mathrm{C}}')
  = (\boldsymbol{\rho}_{u,\mathrm{R}}, \boldsymbol{\rho}_{u,\mathrm{L}}, \boldsymbol{\rho}_{u,\mathrm{P}}, \boldsymbol{\rho}_{u,\mathrm{C}}).
\end{equation}
In part-to-surface cross-attention over invariant $\{\mathbf{h}_u^{(L)}\}$, all four part nodes share the same query, key, value, and output projections. The subsequent part-to-part self-attention layer omits positional encoding and is permutation-equivariant across the four parts. Both attention stages therefore preserve the $\mathrm{L} \leftrightarrow \mathrm{R}$ swap and yield Eq.~\eqref{eq:part_equiv}. In Eq.~\eqref{eq:part_readout}, the three finger terms satisfy $\mathbf{p}_{\mathrm{L}}' + \mathbf{p}_{\mathrm{R}}' = \mathbf{p}_{\mathrm{L}} + \mathbf{p}_{\mathrm{R}}$, $|\mathbf{p}_{\mathrm{L}}' - \mathbf{p}_{\mathrm{R}}'| = |\mathbf{p}_{\mathrm{L}} - \mathbf{p}_{\mathrm{R}}|$, and $\mathbf{p}_{\mathrm{L}}' \odot \mathbf{p}_{\mathrm{R}}' = \mathbf{p}_{\mathrm{L}} \odot \mathbf{p}_{\mathrm{R}}$, while $\mathbf{p}_{\mathrm{P}}'$ and $\mathbf{p}_{\mathrm{C}}'$ stay fixed. Applying the MLP $\psi$ and linear prediction heads therefore yields $\mathbf{z}' = \mathbf{z}$, identical auxiliary classification logits, and $f_\theta(g', \mathcal{P}) = f_\theta(g, \mathcal{P})$.
\end{proof}

\begin{remark}[Scope of Exact Invariance]
  \label{rem:c2_scope}
  Proposition~\ref{prop:c2_inv} guarantees exact $C_2$ invariance for $s^{\mathrm{pred}} = f_\theta(g, \mathcal{P})$ and pure ranking ($\alpha = 1.0$); training-only amodal distillation preserves this guarantee. Under GPU floating-point arithmetic, rounding stays at machine precision (Table~\ref{tab:app_c2_consistency}). When fusion ($\alpha < 1.0$) or upstream NMS uses asymmetric detector scores $s^{\mathrm{orig}}$, end-to-end consistency also reflects the base detector's symmetry.
\end{remark}

\subsection{Empirical $C_2$ Rotation Consistency}
\label{app:c2_consistency}

Architectural $C_2$ equivariance eliminates ranking inconsistency where data augmentation fails (Table~\ref{tab:app_c2_consistency}). Across 4,555 RealSense poses (18 scenes), $C_2$-augmented baselines still incur $9.00\%$--$19.11\%$ top-50 rank flips ($0.1135$--$0.2697$ mean drift), and \textsc{GE-HGN} without equivariance still flips $8.56\%$ even with $C_2$ augmentation ($19.78\%$ without it). Meanwhile, strictly symmetric baselines trail \textsc{GE-HGN} by $1.68$--$8.78$ AP, showing that \textsc{GE-HGN} achieves $0.00\%$ flip rate without sacrificing accuracy.

\begin{table}[!htbp]
  \caption{\textbf{Empirical $C_2$ rotation consistency across 4,555 RealSense poses from 18 test scenes.} Score drift is measured on frame-standardized scores $\tilde{s}$ under $R_x(\pi)$ alongside RealSense benchmark AP (RS: RealSense). Both \textsc{GE-HGN} w/o Equiv.\ rows isolate training-time $C_2$ augmentation from architectural equivariance, with the first matching Table~\ref{tab:ablation}a and Appendix~\ref{app:impl}.}
  \label{tab:app_c2_consistency}
  \centering
  \footnotesize
  \renewcommand{\arraystretch}{1.06}
  \setlength{\tabcolsep}{3pt}
  \begin{tabularx}{\textwidth}{ll>{\hsize=1.18\hsize}Y>{\hsize=1.18\hsize}Y>{\hsize=0.92\hsize}Y>{\hsize=0.72\hsize}Y}
    \toprule
    Estimator & Symmetry mechanism & Mean $|\tilde{s}(g) - \tilde{s}(g')|$ & Max $|\tilde{s}(g) - \tilde{s}(g')|$ & Top-50 flip & RS AP \\
    \midrule
    PointNetGPD & $C_2$ data augmentation & 0.2697 & 2.0872 & 19.11\% & 35.93 \\
    GTG 2.0 & $C_2$ data augmentation & 0.2655 & 2.4239 & 18.22\% & 39.41 \\
    GraRe & $C_2$ data augmentation & 0.1827 & 1.9125 & 13.89\% & 37.87 \\
    SE(3)-Dif & Scene SE(3) equivariance & 0.1573 & 2.1743 & 10.00\% & 36.81 \\
    GraspGen & $C_2$ data augmentation & 0.1302 & 1.7769 & 9.33\% & 36.33 \\
    GIGA & $C_2$ data augmentation & 0.1135 & 1.0743 & 9.00\% & 39.68 \\
    6-DoF GraspNet & Symmetric gripper point set & 0.0016 & 0.7901 & 0.11\% & 36.98 \\
    EdgeGrasp & Symmetric contact-point pair & \textbf{0.0000} & \textbf{0.0000} & \textbf{0.00\%} & 32.92 \\
    VN-EdgeGrasp & SE(3) + symmetric contact pair & \textbf{0.0000} & \textbf{0.0000} & \textbf{0.00\%} & 34.03 \\
    NeuGraspNet & Input quaternion canonicalization & \textbf{0.0000} & \textbf{0.0000} & \textbf{0.00\%} & 40.02 \\
    \midrule
    \textsc{GE-HGN} w/o Equiv.\ (no $C_2$ aug.) & None & 0.2488 & 3.2387 & 19.78\% & 41.69 \\
    \textsc{GE-HGN} w/o Equiv.\ (with $C_2$ aug.) & $C_2$ data augmentation & 0.1086 & 1.1564 & 8.56\% & \textbf{41.74} \\
    \rowcolor{oursbg}\textsc{GE-HGN} & Equivariant heterogeneous graph & \textbf{0.0000} & \textbf{0.0000} & \textbf{0.00\%} & 41.70 \\
    \bottomrule
  \end{tabularx}
\end{table}

\FloatBarrier
\section{Benchmark Suite, Baselines, and Implementation Details}
\label{app:details}

\subsection{Frozen Detector Suite and Supervision Pipeline}
\label{app:norm_def}

\textsc{GenRe} pools 19 frozen 6-DoF detectors across all 190 GraspNet-1Billion scenes at 256 views per scene, totaling $384.08$M labeled poses ($226.85$M RealSense, $157.23$M Kinect; Table~\ref{tab:app_detectors}). Detectors using Franka Panda or Robotiq conventions map analytically to the canonical GraspNet frame via fingertip-preserving rigid transforms. Object-centric detectors (ZeroGrasp, GraspGen, SE(3)-Dif, and 6-DoF GraspNet) receive identical GraspNet-1Billion instance masks before pose generation, and GSNet uses public community checkpoints.

\begin{table}[!htbp]
  \caption{\textbf{Catalog of all 19 frozen detectors and 35 evaluation suites in \textsc{GenRe}.} Columns report method paradigm, supported cameras (RS: RealSense, KN: Kinect), and total labeled poses in millions (RS / KN) across all 190 scenes. Three detectors release RealSense-only checkpoints, so the benchmark comprises 19 RealSense and 16 Kinect suites.}
  \label{tab:app_detectors}
  \centering
  \footnotesize
  \renewcommand{\arraystretch}{1.06}
  \setlength{\tabcolsep}{4pt}
  \begin{tabularx}{\textwidth}{llYY}
    \toprule
    Detector & Paradigm & Cameras & Poses (M) \\
    \midrule
    RNGNet \citep{chen2024rngnet} & End-to-end region & RS, KN & 4.91 / 6.41 \\
    FineGrasp \citep{du2026finegrasp} & End-to-end sparse 3D & RS & 31.57 / -- \\
    EconomicGrasp \citep{wu2024economic} & End-to-end economic & RS, KN & 49.81 / 49.81 \\
    SBG \citep{ma2022scalebalanced} & End-to-end scale-balanced & RS & 6.80 / -- \\
    HGGD \citep{chen2023hggd} & End-to-end 2D heatmap & RS, KN & 3.65 / 3.93 \\
    FGC-GraspNet \citep{lu2022hybrid} & End-to-end multi-resolution & RS & 7.34 / -- \\
    GraspNet \citep{fang2020graspnet} & End-to-end PointNet++ & RS, KN & 8.04 / 4.86 \\
    GSNet \citep{wang2021graspness} & End-to-end graspness & RS, KN & 13.62 / 6.77 \\
    RGBMatters \citep{gou2021rgb} & End-to-end analytic width & RS, KN & 5.09 / 4.58 \\
    ZeroGrasp \citep{iwase2025zerograsp} & 3D completion + grasp & RS, KN & 5.88 / 4.74 \\
    Contact-GraspNet \citep{sundermeyer2021contactgraspnet} & Contact-point prediction & RS, KN & 15.63 / 11.22 \\
    GraspGen \citep{murali2025graspgen} & SE(3) diffusion + point transformer & RS, KN & 11.61 / 6.91 \\
    SE(3)-Dif \citep{urain2023se3dif} & Energy-based diffusion & RS, KN & 3.33 / 1.97 \\
    GPG \citep{tenpas2018using} & Analytic Darboux sampler & RS, KN & 8.18 / 8.93 \\
    VGN \citep{breyer2020vgn} & 3D TSDF CNN & RS, KN & 12.34 / 11.75 \\
    6-DoF GraspNet \citep{mousavian20196dof} & IMLE-GAN + evaluator & RS, KN & 3.89 / 2.15 \\
    VN-EdgeGrasp \citep{huang2023edge} & SE(3)-equivariant GNN & RS, KN & 11.44 / 10.68 \\
    EdgeGrasp \citep{huang2023edge} & Contact-edge GNN & RS, KN & 11.44 / 10.68 \\
    GIGA \citep{jiang2021giga} & 3D TSDF implicit field & RS, KN & 12.31 / 11.86 \\
    \midrule
    \textbf{Total (35 suites)} & \textbf{19 detectors} & \textbf{19 RS / 16 KN} & \textbf{226.85 / 157.23} \\
    \bottomrule
  \end{tabularx}
\end{table}

\parhead{Canonical Pose and Physical Labeling.}
Each canonical pose is stored as $g_i = (\mathbf{R}_i, \mathbf{t}_i, w_i, h_i, d_i) \in \mathbb{R}^{15}$ with fixed GraspNet finger height $h_i = 2$\,cm. Before scoring, \textsc{GenRe} strips $s_i^{\mathrm{orig}}$ and instance masks so every estimator uses only $g_i$ and $\mathcal{P}$, and computes the physical targets $(\mu_i, c_i, e_i, y_i)$ from Section~\ref{sec:genre} offline via \texttt{graspnetAPI}.

\parhead{Balanced Training Objective.}
In Eq.~\eqref{eq:genre_loss}, Smooth-L1 regression $\mathcal{L}_{\mathrm{reg}}$ uses continuous friction $\mu_{\mathrm{exact}}$ in $y_i$ and averages equally across active detectors and physical categories with weight ratios capped at 10. Pairwise RankNet $\mathcal{L}_{\mathrm{rank}}$ quantizes friction into 12 levels ($\mu_{12} \in \{0.1, \dots, 1.2\}$) to form $y_i^{(12)}$ and scores all strictly ordered intra-frame pairs ($y_i^{(12)} > y_j^{(12)}$) across detectors via $\mathrm{softplus}(s_j^{\mathrm{pred}} - s_i^{\mathrm{pred}})$. Its inverse pair weights $w_{ij} = (N_{d_i} N_{d_j})^{-1}$ use the post-sampling detector counts $N_d$ within each 1,024-pose frame batch so high-density pose sets do not dominate optimization.

\parhead{Winsorized Z-Score Normalization.}
\textsc{GenRe} standardizes each frame independently before fusion in Eq.~\eqref{eq:score_fusion}. For frames with $N \ge 50$ poses and $Q_{0.99} > Q_{0.01}$, we compute $\mu_w, \sigma_w$ after clipping scores to $[Q_{0.01}, Q_{0.99}]$ and form $u_i = (s_i - \mu_w)/\sigma_w$ with bounds $u_{\mathrm{lo}}, u_{\mathrm{hi}}$. In-range scores stay linear ($\tilde{s}_i = u_i$), while outliers beyond $u_{\mathrm{b}} \in \{u_{\mathrm{lo}}, u_{\mathrm{hi}}\}$ map monotonically via $u_{\mathrm{b}} + \tau(u_i - u_{\mathrm{b}})$, where $\tau(\Delta) = 0.8\tanh(\Delta) + 0.2\,\Delta / (1 + |\Delta|)$. Smaller frames ($2 \le N < 50$) use standard Z-scores, and constant scores such as GPG map to $\tilde{s}_i^{\mathrm{orig}} = 0$ (reducing Eq.~\eqref{eq:score_fusion} to pure ranking).

\subsection{Baseline Descriptions and Adaptation Fidelity}

\parhead{Controlled Frozen-Pose Protocol.}
All 17 learned baselines retain their native local encoders and input budgets and train from scratch under Eq.~\eqref{eq:genre_loss} with $\lambda_{\mathrm{aux}} = 0$ (Table~\ref{tab:app_baseline_desc}). Pose-refinement methods such as GPR \citep{wei2021gpr} alter predicted poses and widths and therefore lie outside frozen-pose re-ranking.

\parhead{Adaptation Fidelity.}
For fair comparison across coupled pipelines, \textsc{GenRe} isolates each baseline's core scoring backbone on frozen poses: NeuGraspNet \citep{jauhri2024neugraspnet} drops rendering-based pose generation, and GraRe \citep{yuan2026grare} runs in pure-geometry mode without $s_i^{\mathrm{orig}}$ or object masks. All other coupled baselines likewise retain their native scoring backbones listed in Table~\ref{tab:app_baseline_desc}.

\begin{table}[!htbp]
  \caption{\textbf{Taxonomy, geometric representation, and input budgets of all 18 baseline estimators in \textsc{GenRe}.} All 17 learned baselines train from scratch on identical stripped canonical poses and single-view point clouds under Eq.~\eqref{eq:genre_loss} ($\lambda_{\mathrm{aux}} = 0$). Coupled pose-generation and ensemble methods retain their core single-model scoring backbones for controlled comparison.}
  \label{tab:app_baseline_desc}
  \centering
  \scriptsize
  \renewcommand{\arraystretch}{1.05}
  \setlength{\tabcolsep}{5pt}
  \begin{tabularx}{\textwidth}{llX}
    \toprule
    Family & Estimator & Geometric representation and input budget \\
    \midrule
    Analytic & GPG Antipodal \citep{tenpas2018using} & Darboux antipodal contact, center-of-mass alignment, 4\,mm voxel, 12\,mm band. \\
    \midrule
    Point & GPD \citep{tenpas2017grasp} & 15-channel 3-view orthographic projections on $60^3$ grid at 3\,mm + 2D CNN. \\
          & PointNetGPD \citep{liang2019pointnetgpd} & Closing-region canonical cloud with 500 points + PointNet. \\
          & 6-DoF GraspNet \citep{mousavian20196dof} & Local cloud with 1,024 points + gripper points, 128 clusters at $r{=}2$\,cm. \\
          & REGNet \citep{zhao2021regnet} & Stage-3 gripper grouping on 2,048 points, 128 groups at $r{=}6$\,cm. \\
          & MSCQ-OPNet \citep{ma2022scalebalanced} & Multi-scale cylinder grouping on 4,096 points at $r{=}8$\,cm + OperationNet. \\
          & GenGrasp \citep{ma2024domainprior} & Gripper-aligned cloud with 512 points, set abstraction ($256 \to 64$) + GraspScoreNet. \\
          & GraRe \citep{yuan2026grare} & Pure-geometry multi-shell cloud with 256 points in $r{=}4$\,cm, width 128 + Pose-FiLM. \\
    \midrule
    Graph & GPNet \citep{wu2020gpnet} & Dual-branch classifier on 2,048 scene and 50 local points at 4\,mm voxel. \\
          & L2G \citep{alliegro2022l2g} & Local-global GraphConv over 512 points with 50-NN neighborhood aggregation. \\
          & EdgeGrasp \citep{huang2023edge} & Contact-edge GNN at 4.5\,mm voxel, $r{=}5$\,cm ball, up to 128 neighbors. \\
          & GTG 2.0 \citep{moghadam2025gtg2} & Single-model inner/outer gripper boxes (70/70 points, 5\,mm voxel), $L{=}3$, $k{=}5$ MaxSAGE GNN. \\
    \midrule
    Volumetric & VGN \citep{breyer2020vgn} & Tabletop-aligned $40^3$ TSDF over 30\,cm workspace + 3D CNN. \\
               & GIGA \citep{jiang2021giga} & Tabletop-aligned $40^3$ TSDF + ConvONet tri-plane affordance field. \\
               & NeuGraspNet \citep{jauhri2024neugraspnet} & $40^3$ tri-plane neural surface field + 64-point $k{=}16$ local gripper DGCNN. \\
    \midrule
    Generative & SE(3)-Dif \citep{urain2023se3dif} & Vector-Neuron PointNet SE(3) diffusion energy field over 512 points, scale 8.0. \\
               & GraspGen \citep{murali2025graspgen} & Point Transformer v3 discriminator in gripper frame up to 3,500 points. \\
    \midrule
    Equivariant & VN-EdgeGrasp \citep{huang2023edge} & Vector-Neuron SE(3)-equivariant contact-edge GNN, $r{=}5$\,cm, $\le 128$ neighbors. \\
    \bottomrule
  \end{tabularx}
\end{table}

\subsection{Training Hyperparameters, Architecture, and Splits}
\label{app:impl}

\parhead{Shared Recipe and Exceptions.}
All 17 learned baselines and \textsc{GE-HGN} share the same training recipe and loss weights in Eq.~\eqref{eq:genre_loss} (Table~\ref{tab:app_hyperparams}). For numerical stability, five architectures without batch normalization or using Vector Neurons or 3D Transformers (VN-EdgeGrasp, EdgeGrasp, SE(3)-Dif, L2G, and GraspGen) use a $1{\times}10^{-4}$ base learning rate instead of $3{\times}10^{-4}$.

\begin{table}[!htbp]
  \caption{\textbf{Shared benchmark hyperparameters and \textsc{GE-HGN}-specific settings in \textsc{GenRe}.} All 17 learned baselines follow the top protocol with $\lambda_{\mathrm{aux}} = 0$ (five models use $10^{-4}$ base LR as noted in text). Amodal distillation runs only during training with zero inference cost (BCE: binary cross-entropy, BF16 AMP: bfloat16 mixed precision, FP32: 32-bit float).}
  \label{tab:app_hyperparams}
  \centering
  \footnotesize
  \renewcommand{\arraystretch}{1.05}
  \setlength{\tabcolsep}{4pt}
  \begin{tabularx}{\textwidth}{lllX}
    \toprule
    Scope & Hyperparameter & Value & Protocol details \\
    \midrule
    Shared   & Training split & 100 scenes, 25,600 frames & Separate models per camera \\
    protocol & Epochs / step batch & 80 / $2 \times 1{,}024$ poses & 2 point clouds $\times 1{,}024$ pooled poses \\
             & Pose sampling & Balanced sampling & Equalized across $\{\mathcal{D}_k\}$ and $y_i$ categories \\
             & Symmetry augmentation & Random $\pi$-rotations & Around approach axis during training \\
             & Optimizer / weight decay & AdamW / $10^{-4}$ & Zero decay on norms and biases \\
             & Learning rate schedule & $3{\times}10^{-4} \to 3{\times}10^{-6}$ & 1-epoch warmup + cosine, $10^{-4}$ for 5 baselines \\
             & Loss weights, Eq.~\eqref{eq:genre_loss} & $\lambda_{\mathrm{rank}}{=}0.5,\; \lambda_{\mathrm{cls}}{=}0.2$ & Smooth-L1 $\mathcal{L}_{\mathrm{reg}}$, RankNet $\mathcal{L}_{\mathrm{rank}}$, BCE on $c_i, e_i$ \\
             & Grad clip / precision / seed & 1.0 / BF16 AMP / 42 & Geometric queries computed in FP32 \\
             & Post-hoc inference & Winsorized Z-score + NMS & Eq.~\eqref{eq:score_fusion} fusion or pure ranking ($\alpha{=}1.0$), top-50 poses \\
    \midrule
    \textsc{GE-HGN} & Inner / outer point budget & 70 / 70 points & Pre-voxelized on 5\,mm camera-frame grid \\
    specific        & Gripper box dimensions & 6, 3, 3\,cm & Inner crop depth, inner crop height, outer margin \\
                    & Surface graph $k$-NN & $k{=}8$, cutoff 3.5\,cm & $L{=}3$ GNN layers, edge-gated mean + max \\
                    & Heterogeneous part nodes & $\{\mathrm{L}, \mathrm{R}, \mathrm{P}, \mathrm{C}\}$ & Two fingers, palm, and closing center \\
                    & Hidden / head widths & 104 / 112, dropout 0.1 & 0.53M trainable parameters \\
                    & Amodal distillation $\mathcal{L}_{\mathrm{aux}}$ & $\lambda_{\mathrm{aux}}{=}1.0,\; \beta_1{=}0.2,\; \beta_2{=}0.1$ & Joint CAD teacher on scenes 0--99, zero inference cost \\
    \bottomrule
  \end{tabularx}
\end{table}

\parhead{Architecture Equations and Feature Dimensions.}
With hidden width $D = 104$ and readout width $H = 112$, \textsc{GE-HGN} encodes $18$-D surface inputs $\mathbf{h}_u^{(0)}$ via $\mathrm{LN}(\mathrm{Linear}(\mathrm{GELU}(\mathrm{LN}(\mathrm{Linear}(\cdot)))))$ and $10$-D $k$-NN edge inputs $\mathbf{e}_{uv}$ via $\mathrm{Linear}(\mathrm{GELU}(\mathrm{LN}(\mathrm{Linear}(\cdot))))$ into $\tilde{\mathbf{e}}_{uv} \in \mathbb{R}^{D}$. At each surface layer $l \in \{0, \dots, L-1\}$, edge-gated messages in Eq.~\eqref{eq:surface_mp} follow
\begin{equation}
  \label{eq:edge_gate_msg}
  \mathbf{g}_{uv}^{(l)} = \sigma\bigl(\mathbf{W}_{\mathrm{src}}^{(l)}\mathbf{h}_u^{(l)} + \mathbf{W}_{\mathrm{nbr}}^{(l)}\mathbf{h}_v^{(l)} + \mathbf{W}_{\mathrm{e}}^{(l)}\tilde{\mathbf{e}}_{uv} + \mathbf{b}_{\mathrm{e}}^{(l)}\bigr), \qquad
  \mathbf{m}_{uv}^{(l)} = \mathbf{g}_{uv}^{(l)} \odot \bigl(\mathbf{W}_{\mathrm{v}}^{(l)}\mathbf{h}_v^{(l)} + \mathbf{b}_{\mathrm{v}}^{(l)} + \tilde{\mathbf{e}}_{uv}\bigr),
\end{equation}
where $\sigma$ is the logistic sigmoid, masked mean and max poolings output $\mathbf{0}$ if $\mathcal{N}(u) = \emptyset$, and $\phi(\cdot) = \mathrm{GELU}(\mathrm{LN}(\mathbf{W}_{\mathrm{upd}}^{(l)}[\cdot] + \mathbf{b}_{\mathrm{upd}}^{(l)}))$. An identical cross-jaw antipodal layer ($k_{\mathrm{opp}} = 4$, $2.5$\,cm cutoff, $9$-D $C_2$-invariant pair features, learnable missing-opposite fallback token) then refines inner surface nodes. For readout, $9$-D part inputs $\mathbf{p}_m^{(0)}$ map linearly to $\mathbb{R}^{D}$ plus learned part-type embeddings sharing one type across $\{\mathrm{L}, \mathrm{R}\}$, and $6$-D relative vectors $\boldsymbol{\rho}_{um}$ project to $\mathbf{r}_{um} \in \mathbb{R}^{D}$. Four-head cross-attention ($d_h = 26$) computes queries $\mathbf{q}_m = \mathbf{W}_Q\mathbf{p}_m^{(0)}$ and injects $\boldsymbol{\rho}_{um}$ additively via $(\mathbf{k}_{um}, \mathbf{v}_{um}) = \mathbf{W}_{KV}(\mathbf{h}_u^{(L)} + \mathbf{r}_{um})$ with residual output projection $\mathbf{W}_O$. A pre-norm four-head Transformer encoder layer (feedforward width $2D$, GELU, zero positional encoding) yields $\{\mathbf{p}_{\mathrm{L}}, \mathbf{p}_{\mathrm{R}}, \mathbf{p}_{\mathrm{P}}, \mathbf{p}_{\mathrm{C}}\}$, and Eq.~\eqref{eq:part_readout} applies $\psi(\cdot) = \mathrm{GELU}(\mathrm{LN}(\mathrm{Linear}(5D, H)))$ followed by $0.1$ dropout and linear heads for $s_i^{\mathrm{pred}}$, $c_i$, and $e_i$.

\parhead{Amodal Distillation Formulation.}
Full \textsc{GE-HGN} sets $\lambda_{\mathrm{aux}} = 1.0$ in Eq.~\eqref{eq:genre_loss} and trains an identical-architecture teacher jointly from scratch outside the inference module. The teacher encodes $5$\,mm complete CAD surface clouds built strictly on training scenes 0--99 under balanced Smooth-L1 loss $\mathcal{L}_{\mathrm{priv}}$ against $y_i$. Stop-gradient distillation sets $\mathcal{L}_{\mathrm{kd}} = \mathcal{L}_{\mathrm{jaw}} + 0.1\,\mathcal{L}_{\mathrm{soft}}$. Using $v_y$ from Eq.~\eqref{eq:c2_action}, $\mathcal{L}_{\mathrm{jaw}}$ forms the $C_2$-invariant pair $\frac{1}{2}(\mathbf{p}_{\mathrm{L}} + \mathbf{p}_{\mathrm{R}}) \pm \frac{v_y}{2}(\mathbf{p}_{\mathrm{R}} - \mathbf{p}_{\mathrm{L}})$ and applies Smooth-L1 after linear projection and per-jaw LayerNorm, while $\mathcal{L}_{\mathrm{soft}}$ matches teacher scores. A three-output linear head on $\mathbf{z}_i$ computes $\mathcal{L}_{\mathrm{occ}} = \mathcal{L}_{\mathrm{back}} + \mathcal{L}_{\mathrm{fill}} + \mathcal{L}_{\mathrm{com}}$. These terms apply BCE to rear-side CAD contact ($\ge 3$ inner points), Smooth-L1 to amodal width fill, and masked Smooth-L1 to center-of-mass lever arm ($\le 0.25$\,m). All distillation losses are detector-balanced and discarded at inference.

\parhead{Ablation Variant Definitions.}
Each variant in Table~\ref{tab:ablation}a removes one component of \textsc{GE-HGN} under the same training recipe:
\begin{itemize}\setlength{\itemsep}{2pt}
  \item \textbf{w/o Equiv.} Uses signed coordinates $(x, y, z)$, signed offsets $(\Delta x, \Delta y, \Delta z)$, separate finger distances $(d_{\mathrm{L}}, d_{\mathrm{R}})$, ordered readout $[\mathbf{p}_{\mathrm{L}}, \mathbf{p}_{\mathrm{R}}, \mathbf{p}_{\mathrm{P}}, \mathbf{p}_{\mathrm{C}}]$, and no $C_2$ augmentation.
  \item \textbf{w/o Msg.} Sets $L = 0$ in Eq.~\eqref{eq:surface_mp}, feeding pointwise features $\mathbf{h}_u^{(0)}$ directly into part cross-attention.
  \item \textbf{w/o Part.} Replaces part nodes and attention with $C_2$-invariant global mean/max pooling over $\{\mathbf{h}_u^{(L)}\}$ plus global pose context.
  \item \textbf{w/o Dist.} Sets $\lambda_{\mathrm{aux}} = 0$ in Eq.~\eqref{eq:genre_loss}, leaving inference architecture and $0.53$M parameters unchanged.
\end{itemize}

\parhead{Unseen-Detector Split.}
In Section~\ref{sec:exp_zeroshot}, we hold out five detectors $\mathcal{D}_{\mathrm{out}}$ spanning end-to-end, generative, and analytic paradigms (HGGD, GraspNet, ZeroGrasp, SE(3)-Dif, and GPG), training on the remaining 14 RealSense and 11 Kinect detectors.

\FloatBarrier
\section{Complete Benchmark Results and Stability}
\label{app:full_bench}

\subsection{Cross-Detector Paradigm Evaluation in Figure~\ref{fig:teaser}}
Table~\ref{tab:app_paradigm_eval} details the paradigm comparison in Figure~\ref{fig:teaser} over all 19 RealSense detectors ($\alpha = 0.9$). Because end-to-end detectors cannot re-score others, \emph{Original} reports the 19-detector original mean ($28.04$ vs.\ $56.56$ AP for \emph{Oracle}; the 9 end-to-end detectors alone likewise average $43.87$ vs.\ $74.04$ AP). All six pretrained \emph{Sampling-Eval} models fall below original scores, while the five native GraRe checkpoints \citep{yuan2026grare} gain only $+2.18$ AP overall: on GraRe's own five source detectors, they add $+4.18$ AP in-domain ($48.03$ to $52.21$) but drop to $47.09$ AP ($-0.94$) cross-detector. In Figure~\ref{fig:teaser} (top), \emph{Specialist} uses pretrained GraspGen and \emph{Generalist} uses zero-shot \textsc{GE-HGN} (\emph{w/o $\mathcal{D}_{\mathrm{out}}$}); same-architecture specialists appear in Figure~\ref{fig:spec_vs_gen}.

\begin{table}[!htbp]
  \caption{\textbf{Per-instance cross-detector paradigm evaluation in Figure~\ref{fig:teaser}.} Every standalone evaluator scores all 19 frozen RealSense detectors on GraspNet-1Billion (90 test scenes, official \texttt{graspnetAPI} AP). Columns report default fusion ($\alpha{=}0.9$), gain over \emph{Original} ($\Delta$), and pure ranking ($\alpha{=}1.0$).}
  \label{tab:app_paradigm_eval}
  \centering
  \footnotesize
  \renewcommand{\arraystretch}{1.12}
  \setlength{\tabcolsep}{4pt}
  \begin{tabularx}{\textwidth}{llYYY}
    \toprule
    Paradigm & Evaluator instance & All-19 AP ($\alpha{=}0.9$) & $\Delta$ vs.\ Detector & Pure AP ($\alpha{=}1.0$) \\
    \midrule
    \emph{Original} & \emph{19 detectors (original scores)} & \emph{28.04} & \emph{--} & \emph{28.04} \\
    \midrule
    Sampling-Eval & GraspGen \citep{murali2025graspgen} & 25.29 & $-2.74$ & 24.27 \\
                  & 6-DoF GraspNet \citep{mousavian20196dof} & 27.43 & $-0.60$ & 25.36 \\
                  & SE(3)-Dif \citep{urain2023se3dif} & 27.51 & $-0.52$ & 26.13 \\
                  & GIGA \citep{jiang2021giga} & 24.97 & $-3.07$ & 23.60 \\
                  & EdgeGrasp \citep{huang2023edge} & 24.79 & $-3.24$ & 21.35 \\
                  & VN-EdgeGrasp \citep{huang2023edge} & 24.58 & $-3.46$ & 22.34 \\
                  & \emph{Mean (6 pretrained models)} & \emph{25.76} & \emph{$-2.27$} & \emph{23.84} \\
    \midrule
    Post-hoc      & GraRe (EconomicGrasp) \citep{yuan2026grare} & 28.77 & $+0.73$ & 28.14 \\
                  & GraRe (RNGNet) & 29.04 & $+1.01$ & 28.30 \\
                  & GraRe (SBG) & 31.48 & $+3.44$ & 31.00 \\
                  & GraRe (HGGD) & 29.31 & $+1.28$ & 28.63 \\
                  & GraRe (GraspNet) & 32.50 & $+4.46$ & 32.12 \\
                  & \emph{Mean (5 native models)} & \emph{30.22} & \emph{$+2.18$} & \emph{29.64} \\
    \midrule
    \rowcolor{oursbg}Generalist & \textsc{GE-HGN} (Ours) & \textbf{41.70} & \textbf{$+$13.66} & \textbf{41.64} \\
    \emph{Oracle} & \emph{Ground-truth ranking} & \emph{56.56} & \emph{$+$28.52} & \emph{56.56} \\
    \bottomrule
  \end{tabularx}
\end{table}

\subsection{Complete 18-Baseline Comparison and Multi-Seed Stability}

\parhead{Complete 18-Baseline Comparison.}
\textsc{GE-HGN} ranks first across all 18 baselines, splits, and cameras (Table~\ref{tab:app_all_baselines}). Every learned baseline beats \emph{Original} and analytic GPG Antipodal: contact-edge graphs score $31.74$--$34.03$ RealSense AP, volumetric and gripper-graph models reach $39.41$--$40.02$ AP, and \textsc{GE-HGN} leads NeuGraspNet by $+1.68$/$+1.38$ AP across every split.

\begin{table}[!htbp]
  \caption{\textbf{Full benchmark comparison across all 18 baselines in \textsc{GenRe}.} Cells report RealSense / Kinect AP averaged across 19 RealSense and 16 Kinect detectors on the \emph{Seen}, \emph{Similar}, and \emph{Novel} splits. All learned estimators train from scratch under the shared protocol in Appendix~\ref{app:impl}, with \emph{Original} and \emph{Oracle} shown as reference bounds.}
  \label{tab:app_all_baselines}
  \centering
  \footnotesize
  \renewcommand{\arraystretch}{1.13}
  \setlength{\tabcolsep}{4pt}
  \begin{tabularx}{\textwidth}{lYYYY}
    \toprule
    Estimator & Seen & Similar & Novel & Average \\
    \midrule
    \emph{Original} & 36.6 / 29.1 & 32.8 / 25.8 & 14.7 / 10.5 & 28.04 / 21.80 \\
    \midrule
    GPG Antipodal \citep{tenpas2018using} & 37.8 / 32.0 & 35.3 / 28.6 & 16.2 / 11.6 & 29.78 / 24.04 \\
    GPNet \citep{wu2020gpnet} & 41.9 / 34.4 & 36.5 / 29.8 & 16.8 / 11.7 & 31.74 / 25.29 \\
    EdgeGrasp \citep{huang2023edge} & 43.6 / 35.3 & 37.5 / 28.1 & 17.6 / 11.4 & 32.92 / 24.95 \\
    VN-EdgeGrasp \citep{huang2023edge} & 44.7 / 36.5 & 39.3 / 30.3 & 18.2 / 11.8 & 34.03 / 26.20 \\
    REGNet \citep{zhao2021regnet} & 46.9 / 36.2 & 41.4 / 30.7 & 18.7 / 11.6 & 35.68 / 26.18 \\
    PointNetGPD \citep{liang2019pointnetgpd} & 46.5 / 37.8 & 41.8 / 32.9 & 19.4 / 12.9 & 35.93 / 27.87 \\
    GraspGen \citep{murali2025graspgen} & 49.6 / 40.8 & 41.6 / 33.5 & 17.8 / 12.6 & 36.33 / 28.97 \\
    L2G \citep{alliegro2022l2g} & 48.1 / 39.3 & 42.5 / 34.3 & 18.5 / 12.8 & 36.37 / 28.79 \\
    SE(3)-Dif \citep{urain2023se3dif} & 51.1 / 42.1 & 41.4 / 32.9 & 17.9 / 12.7 & 36.81 / 29.27 \\
    6-DoF GraspNet \citep{mousavian20196dof} & 48.9 / 38.8 & 42.8 / 33.0 & 19.2 / 13.5 & 36.98 / 28.44 \\
    VGN \citep{breyer2020vgn} & 49.1 / 40.0 & 42.8 / 34.0 & 19.3 / 13.0 & 37.08 / 28.99 \\
    MSCQ-OPNet \citep{ma2022scalebalanced} & 49.6 / 40.2 & 42.3 / 33.3 & 19.4 / 13.2 & 37.11 / 28.93 \\
    GenGrasp \citep{ma2024domainprior} & 48.9 / 39.2 & 43.0 / 33.8 & 19.9 / 13.2 & 37.26 / 28.74 \\
    GPD \citep{tenpas2017grasp} & 48.1 / 39.9 & 43.7 / 34.8 & 20.4 / 13.6 & 37.41 / 29.42 \\
    GraRe \citep{yuan2026grare} & 49.3 / 40.7 & 43.9 / 35.0 & 20.4 / 13.6 & 37.87 / 29.78 \\
    GTG 2.0 \citep{moghadam2025gtg2} & 50.6 / 40.9 & 46.2 / 36.2 & 21.5 / 14.6 & 39.41 / 30.57 \\
    GIGA \citep{jiang2021giga} & 52.8 / 42.8 & 45.7 / 35.8 & 20.6 / 14.3 & 39.68 / 30.97 \\
    NeuGraspNet \citep{jauhri2024neugraspnet} & 52.8 / 43.3 & 46.1 / 36.5 & 21.2 / 14.9 & 40.02 / 31.55 \\
    \rowcolor{oursbg}\textsc{GE-HGN} & \textbf{54.2 / 45.0} & \textbf{48.5 / 38.4} & \textbf{22.4 / 15.4} & \textbf{41.70 / 32.93} \\
    \midrule
    \emph{Oracle} & \emph{64.6 / 54.8} & \emph{61.2 / 52.4} & \emph{43.9 / 34.2} & \emph{56.56 / 47.16} \\
    \bottomrule
  \end{tabularx}
\end{table}

\parhead{Multi-Seed Reproducibility.}
\label{app:multiseed}
Across three independent 80-epoch runs (seeds 42--44), \textsc{GE-HGN} averages $41.71 \pm 0.06$ AP on RealSense and $32.90 \pm 0.07$ AP on Kinect, with equal stability under pure ranking (Table~\ref{tab:app_multiseed}). These deviations are over $19\times$ smaller than its margin over NeuGraspNet.

\begin{table}[!htbp]
  \caption{\textbf{Multi-seed reproducibility of \textsc{GE-HGN} across both cameras on GraspNet-1Billion.} Each run trains independently from scratch for 80 epochs across all 19 RealSense and 16 Kinect detectors (SD: sample standard deviation). Cells report AP under default fusion across all three splits and average AP under pure ranking ($\alpha = 1.0$).}
  \label{tab:app_multiseed}
  \centering
  \footnotesize
  \renewcommand{\arraystretch}{1.15}
  \setlength{\tabcolsep}{4pt}
  \begin{tabularx}{\textwidth}{l>{\hsize=0.88\hsize}Y>{\hsize=0.88\hsize}Y>{\hsize=0.88\hsize}Y>{\hsize=0.92\hsize}Y>{\hsize=1.44\hsize}Y}
    \toprule
    Run & Seen & Similar & Novel & Average & Pure ranking ($\alpha = 1.0$) \\
    \midrule
    \multicolumn{6}{l}{\emph{RealSense (19 detectors, Original = 28.04 AP)}} \\
    Seed 42 (main) & 54.23 & 48.50 & 22.37 & 41.70 & 41.64 \\
    Seed 43 & 54.13 & 48.52 & 22.34 & 41.66 & 41.60 \\
    Seed 44 & 54.27 & 48.72 & 22.34 & 41.78 & 41.72 \\
    \rowcolor{oursbg}\textbf{Mean $\pm$ SD} & \textbf{54.21 $\pm$ 0.07} & \textbf{48.58 $\pm$ 0.12} & \textbf{22.35 $\pm$ 0.02} & \textbf{41.71 $\pm$ 0.06} & \textbf{41.65 $\pm$ 0.06} \\
    \midrule
    \multicolumn{6}{l}{\emph{Kinect (16 detectors, Original = 21.80 AP)}} \\
    Seed 42 (main) & 44.98 & 38.38 & 15.42 & 32.93 & 32.83 \\
    Seed 43 & 44.95 & 38.10 & 15.41 & 32.82 & 32.72 \\
    Seed 44 & 44.99 & 38.29 & 15.58 & 32.95 & 32.86 \\
    \rowcolor{oursbg}\textbf{Mean $\pm$ SD} & \textbf{44.97 $\pm$ 0.02} & \textbf{38.26 $\pm$ 0.15} & \textbf{15.47 $\pm$ 0.10} & \textbf{32.90 $\pm$ 0.07} & \textbf{32.80 $\pm$ 0.07} \\
    \bottomrule
  \end{tabularx}
\end{table}

\subsection{Complete 35-Suite Per-Detector Results}

\textsc{GE-HGN} improves all 35 evaluation suites without exception, with gains from $+3.4$ to $+29.1$ AP (Table~\ref{tab:app_all_detectors}). Across all 19 RealSense and 16 Kinect suites, it closes $47.9\%$ and $43.9\%$ of the gap from \emph{Original} to \emph{Oracle}.

\FloatBarrier
\begin{table}[!t]
  \caption{\textbf{Complete per-detector AP across all 35 evaluation suites.} Columns report \emph{Original}, \textsc{GE-HGN} with absolute gain \ug{$\Delta$}, and \emph{Oracle} across 19 RealSense and 16 Kinect detectors (RS: RealSense, KN: Kinect). FineGrasp, SBG, and FGC-GraspNet release RealSense-only checkpoints.}
  \label{tab:app_all_detectors}
  \centering
  \footnotesize
  \renewcommand{\arraystretch}{1.05}
  \setlength{\tabcolsep}{2.5pt}
  \begin{tabularx}{\textwidth}{l>{\hsize=0.82\hsize}Y>{\hsize=1.36\hsize}Y>{\hsize=0.82\hsize}Y>{\hsize=0.82\hsize}Y>{\hsize=1.36\hsize}Y>{\hsize=0.82\hsize}Y}
    \toprule
    & \multicolumn{3}{c}{RealSense} & \multicolumn{3}{c}{Kinect} \\
    \cmidrule(lr){2-4}\cmidrule(lr){5-7}
    Detector & Original & \textsc{GE-HGN} & Oracle & Original & \textsc{GE-HGN} & Oracle \\
    \midrule
    RNGNet \citep{chen2024rngnet} & 58.1 & 62.7\ug{4.6} & 78.4 & 53.0 & 57.0\ug{3.9} & 77.3 \\
    FineGrasp \citep{du2026finegrasp} & 55.5 & 63.1\ug{7.7} & 88.0 & -- & -- & -- \\
    EconomicGrasp \citep{wu2024economic} & 52.0 & 63.3\ug{11.3} & 88.8 & 45.3 & 56.2\ug{11.0} & 85.5 \\
    SBG \citep{ma2022scalebalanced} & 47.7 & 57.9\ug{10.2} & 75.5 & -- & -- & -- \\
    HGGD \citep{chen2023hggd} & 46.5 & 53.7\ug{7.2} & 65.5 & 42.1 & 49.3\ug{7.1} & 63.8 \\
    FGC-GraspNet \citep{lu2022hybrid} & 43.2 & 53.3\ug{10.1} & 69.3 & -- & -- & -- \\
    GraspNet \citep{fang2020graspnet} & 35.9 & 55.3\ug{19.5} & 72.6 & 30.6 & 43.7\ug{13.1} & 58.7 \\
    GSNet \citep{wang2021graspness} & 30.6 & 47.3\ug{16.7} & 66.8 & 25.0 & 35.3\ug{10.3} & 49.4 \\
    RGBMatters \citep{gou2021rgb} & 25.4 & 48.6\ug{23.2} & 61.4 & 26.0 & 44.4\ug{18.4} & 57.8 \\
    ZeroGrasp \citep{iwase2025zerograsp} & 25.5 & 37.0\ug{11.4} & 52.7 & 16.5 & 25.1\ug{8.6} & 38.6 \\
    Contact-GraspNet \citep{sundermeyer2021contactgraspnet} & 16.6 & 34.4\ug{17.8} & 48.8 & 20.3 & 34.0\ug{13.7} & 51.0 \\
    GraspGen \citep{murali2025graspgen} & 15.6 & 44.7\ug{29.1} & 61.3 & 17.2 & 41.5\ug{24.2} & 54.9 \\
    SE(3)-Dif \citep{urain2023se3dif} & 14.4 & 25.1\ug{10.7} & 31.2 & 9.4 & 12.8\ug{3.4} & 16.1 \\
    GPG \citep{tenpas2018using} & 12.5 & 39.8\ug{27.3} & 55.6 & 11.3 & 34.5\ug{23.3} & 52.4 \\
    VGN \citep{breyer2020vgn} & 12.0 & 24.5\ug{12.5} & 38.2 & 10.6 & 19.5\ug{9.0} & 32.0 \\
    6-DoF GraspNet \citep{mousavian20196dof} & 11.7 & 22.7\ug{11.0} & 28.3 & 8.9 & 15.5\ug{6.6} & 19.5 \\
    VN-EdgeGrasp \citep{huang2023edge} & 10.7 & 18.2\ug{7.5} & 29.1 & 11.4 & 18.4\ug{7.1} & 31.4 \\
    EdgeGrasp \citep{huang2023edge} & 10.5 & 18.1\ug{7.7} & 29.2 & 10.8 & 18.3\ug{7.5} & 31.3 \\
    GIGA \citep{jiang2021giga} & 8.4 & 22.6\ug{14.2} & 34.0 & 10.6 & 21.4\ug{10.9} & 34.8 \\
    \midrule
    \rowcolor{oursbg}\textbf{Average (19 RS / 16 KN)} & \textbf{28.04} & \textbf{41.70}\ug{13.66} & \textbf{56.56} & \textbf{21.80} & \textbf{32.93}\ug{11.13} & \textbf{47.16} \\
    \bottomrule
  \end{tabularx}
\end{table}

\section{Real-World Deployment and Quantitative Results}
\label{app:real_world}
\label{app:qual_real}

\subsection{Platform, Scene Suite, and Clearing Protocol}
\label{app:real_setup}

\parhead{Hardware and Zero-Shot Deployment.}
All trials run on a 7-DoF Franka Research~3 arm with an $80$\,mm parallel-jaw gripper, a calibrated eye-in-hand RealSense~D435 camera, and an RTX~4080~SUPER workstation (Figure~\ref{fig:realworld}). We deploy the Section~\ref{sec:exp_zeroshot} zero-shot \textsc{GE-HGN} and GTG~2.0 checkpoints without fine-tuning, using $\alpha = 0.8$ on EconomicGrasp, $\alpha = 0.6$ on RNGNet, and pure ranking ($\alpha = 1.0$) on unseen ZeroGrasp.

\begin{figure}[!htbp]
  \centering
  \includegraphics[width=\textwidth]{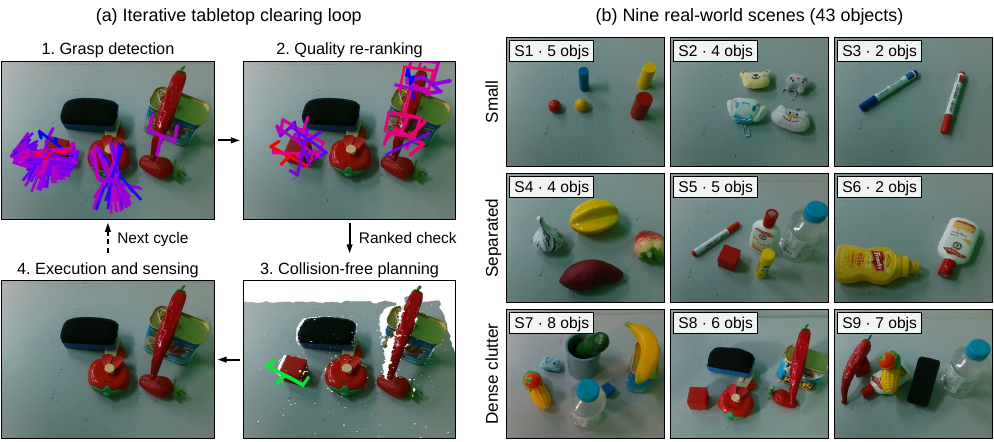}
  \caption{\textbf{Overview of the real-world clearing protocol and scene suite.} (a)~Closed-loop clearing workflow on a dense-clutter frame, where blue to red encodes low to high grasp scores in steps~1--2 and green marks the executed pose in step~3. (b)~Initial top-down views of all nine scenes across small objects (S1--S3), separated layouts (S4--S6), and dense occluded clutter (S7--S9).}
  \label{fig:app_real_setup_overview}
\end{figure}

\parhead{Scene Suite and Reset Protocol.}
Nine scenes built from the 33 objects in Figure~\ref{fig:realworld} cover small (S1--S3), separated (S4--S6), and dense occluded layouts (S7--S9) with 11, 11, and 21 objects (Figure~\ref{fig:app_real_setup_overview}b). Before each trial, objects are reset to the top-down reference layout (43 instances per configuration), yielding 81 clearing trials across three detectors and three estimators (27 trials and 129 instances per estimator).

\parhead{Closed-Loop Clearing Protocol and Metrics.}
In each cycle, a fixed top-down capture yields $\mathcal{P}$, the frozen detector predicts poses, and the estimator re-ranks them via Eq.~\eqref{eq:score_fusion} (Figure~\ref{fig:app_real_setup_overview}a). After filtering and NMS, MoveIt~2 checks up to 50 ranked poses in order and executes the first collision-free trajectory. Trials end after two empty views, no feasible plan, three consecutive failures, or a safety abort; attempts succeed only upon stable bin placement. We report grasp success rate (GSR), object-level scene completion rate (SCR), and full-clear rate.

\subsection{Per-Category Quantitative Results and Failure Breakdown}

\parhead{Per-Category and Unseen-Detector Gains.}
\textsc{GE-HGN} improves grasping across all scene categories and detectors, leading or tying all $9/9$ cells (Table~\ref{tab:app_real_perscene}). It clears all $18/18$ small and separated trials (vs.\ $11/18$ and $13/18$), lifts dense-clutter GSR by $+17.3\%$ ($73.6\%$ to $90.9\%$), and reaches $100.0\%$ small-object SCR on unseen ZeroGrasp where GTG~2.0 drops to $72.7\%$.

\parhead{Scene-Level Paired Uncertainty.}
Across 20,000 paired cluster-bootstrap resamples over the nine scenes, \textsc{GE-HGN} never trails either baseline in any scene ($0/9$ losses). All $95\%$ confidence intervals on pooled gains lie strictly above zero: over \emph{Original}, $+14.3\%$ GSR ($[+5.3, +25.2]$), $+13.2\%$ SCR ($[+6.7, +21.0]$), and $+40.7\%$ full-clear ($[+22.2, +63.0]$); over GTG~2.0, $+8.5\%$ ($[+2.1, +16.3]$), $+10.9\%$ ($[+1.7, +20.3]$), and $+25.9\%$ ($[+7.4, +44.4]$).

\parhead{Physical Failure Breakdown and Clearing Efficiency.}
Across 405 grasp attempts, \textsc{GE-HGN} cuts failures from 29 (\emph{Original}) and 20 (GTG~2.0) to 9 (Table~\ref{tab:app_real_failures}). Empty grasps drop from 18 to 7, slips from 6 to 1, and safety aborts from 3 to 0, raising full-clear rate to $92.6\%$ ($25/27$ trials, $1.07$ attempts/object).

\begin{table}[!htbp]
  \caption{\textbf{Per-category real-world grasping results across nine scenes.} Cells report GSR / SCR ($\%$) and successes/attempts in parentheses; Clears counts full-table clears, and $^*$ denotes an unseen detector.}
  \label{tab:app_real_perscene}
  \centering
  \footnotesize
  \renewcommand{\arraystretch}{1.06}
  \setlength{\tabcolsep}{2.5pt}
  \begin{tabularx}{\textwidth}{l>{\hsize=1.12\hsize}Y>{\hsize=1.12\hsize}Y>{\hsize=1.12\hsize}Y>{\hsize=1.12\hsize}Y>{\hsize=0.52\hsize}Y}
    \toprule
    Estimator & EconomicGrasp & RNGNet & ZeroGrasp$^*$ & Average & Clears \\
    \midrule
    \multicolumn{6}{l}{\emph{Small objects, S1--S3 (11 objects)}} \\
    \emph{Original} & 77.8 / 63.6 (7/9) & 91.7 / \textbf{100.0} (11/12) & \textbf{100.0} / 90.9 (10/10) & 90.3 / 84.8 (28/31) & 6/9 \\
    + GTG~2.0             & 90.0 / 81.8 (9/10) & 91.7 / \textbf{100.0} (11/12) & \textbf{100.0} / 72.7 (8/8) & 93.3 / 84.8 (28/30) & 6/9 \\
    \rowcolor{oursbg}+ \textsc{GE-HGN} & \textbf{91.7} / \textbf{100.0} (11/12) & \textbf{100.0} / \textbf{100.0} (11/11) & \textbf{100.0} / \textbf{100.0} (11/11) & \textbf{97.1} / \textbf{100.0} (33/34) & \textbf{9/9} \\
    \midrule
    \multicolumn{6}{l}{\emph{Separated layouts, S4--S6 (11 objects)}} \\
    \emph{Original} & 80.0 / 72.7 (8/10) & 91.7 / \textbf{100.0} (11/12) & 69.2 / 81.8 (9/13) & 80.0 / 84.8 (28/35) & 5/9 \\
    + GTG~2.0             & \textbf{100.0} / 90.9 (10/10) & \textbf{100.0} / \textbf{100.0} (11/11) & 71.4 / 90.9 (10/14) & 88.6 / 93.9 (31/35) & 7/9 \\
    \rowcolor{oursbg}+ \textsc{GE-HGN} & \textbf{100.0} / \textbf{100.0} (11/11) & \textbf{100.0} / \textbf{100.0} (11/11) & \textbf{84.6} / \textbf{100.0} (11/13) & \textbf{94.3} / \textbf{100.0} (33/35) & \textbf{9/9} \\
    \midrule
    \multicolumn{6}{l}{\emph{Dense clutter, S7--S9 (21 objects)}} \\
    \emph{Original} & 73.1 / 90.5 (19/26) & 78.3 / 85.7 (18/23) & 69.6 / 76.2 (16/23) & 73.6 / 84.1 (53/72) & 3/9 \\
    + GTG~2.0             & 76.2 / 76.2 (16/21) & 84.0 / \textbf{100.0} (21/25) & 76.2 / 76.2 (16/21) & 79.1 / 84.1 (53/67) & 5/9 \\
    \rowcolor{oursbg}+ \textsc{GE-HGN} & \textbf{90.9} / \textbf{95.2} (20/22) & \textbf{95.5} / \textbf{100.0} (21/22) & \textbf{86.4} / \textbf{90.5} (19/22) & \textbf{90.9} / \textbf{95.2} (60/66) & \textbf{7/9} \\
    \midrule
    \multicolumn{6}{l}{\emph{Overall, S1--S9 (43 objects)}} \\
    \emph{Original} & 75.6 / 79.1 (34/45) & 85.1 / 93.0 (40/47) & 76.1 / 81.4 (35/46) & 79.0 / 84.5 (109/138) & 14/27 \\
    + GTG~2.0             & 85.4 / 81.4 (35/41) & 89.6 / \textbf{100.0} (43/48) & 79.1 / 79.1 (34/43) & 84.8 / 86.8 (112/132) & 18/27 \\
    \rowcolor{oursbg}+ \textsc{GE-HGN} & \textbf{93.3} / \textbf{97.7} (42/45) & \textbf{97.7} / \textbf{100.0} (43/44) & \textbf{89.1} / \textbf{95.3} (41/46) & \textbf{93.3} / \textbf{97.7} (126/135) & \textbf{25/27} \\
    \bottomrule
  \end{tabularx}
\end{table}

\begin{table}[!htbp]
  \caption{\textbf{Physical failure breakdown across all 81 real-world trials.} Each estimator runs 27 trials (129 objects); failures partition into empty grasps, lift slips, transport drops, and safety aborts.}
  \label{tab:app_real_failures}
  \centering
  \footnotesize
  \renewcommand{\arraystretch}{1.08}
  \setlength{\tabcolsep}{2.5pt}
  \begin{tabularx}{\textwidth}{l>{\hsize=0.88\hsize}Y>{\hsize=0.96\hsize}Y>{\hsize=0.84\hsize}Y>{\hsize=0.74\hsize}Y>{\hsize=0.66\hsize}Y>{\hsize=0.68\hsize}Y>{\hsize=0.74\hsize}Y>{\hsize=1.80\hsize}Y>{\hsize=1.70\hsize}Y}
    \toprule
    Estimator & Attempts & Successes & Failures & Empty & Slip & Drop & Abort & Full Clears & Attempts/Obj \\
    \midrule
    \emph{Original} & 138 & 109 & 29 & 18 & 6 & 2 & 3 & 14/27 (51.9\%) & 1.27 \\
    + GTG~2.0             & 132 & 112 & 20 & 13 & 6 & \textbf{0} & 1 & 18/27 (66.7\%) & 1.18 \\
    \rowcolor{oursbg}+ \textsc{GE-HGN} & 135 & \textbf{126} & \textbf{9} & \textbf{7} & \textbf{1} & 1 & \textbf{0} & \textbf{25/27 (92.6\%)} & \textbf{1.07} \\
    \bottomrule
  \end{tabularx}
\end{table}

\FloatBarrier
\newpage
\section{Limitations and Paired Failure Mode Analysis}
\label{app:limitations}

\begin{figure}[!htbp]
  \centering
  \includegraphics[width=\textwidth]{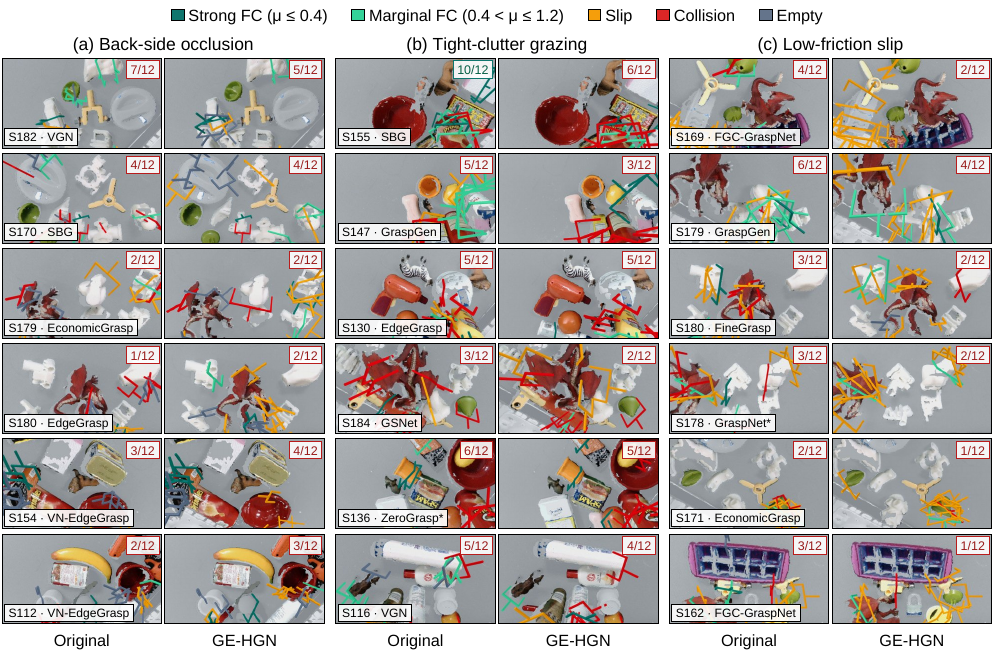}
  \caption{\textbf{Paired qualitative failure rollouts on RealSense.} Top-12 poses after NMS comparing \emph{Original} and \textsc{GE-HGN} across six pairs per regime for (a)~back-side occlusion, (b)~tight-clutter grazing, and (c)~low-friction slip. Top-right badges show force-closure counts and $^*$ denotes an unseen detector.}
  \label{fig:app_failures}
\end{figure}

Remaining ranking errors occur when single-view occlusion, $5$\,mm voxel discretization, or depth noise limits local geometry (Figure~\ref{fig:app_failures}). Across 18 paired RealSense cases, most errors fall into three modes; in hardware deployment, final-pose scores also require an external motion planner (e.g., MoveIt~2) to certify collision-free approach paths.
\begin{enumerate}\setlength{\itemsep}{0pt}\setlength{\parskip}{0pt}\setlength{\topsep}{2pt}
  \item \textbf{Severe Back-Side Occlusion.} Heavy self-occlusion behind tall or stacked objects can leave zero points near the rear finger, causing false positives on empty contacts (Figure~\ref{fig:app_failures}a).
  \item \textbf{Sub-Voxel Grazing Collisions.} Under $5$\,mm voxelization, poses within $1$--$3$\,mm of neighboring objects can pass collision checks yet graze clutter during closure (Figure~\ref{fig:app_failures}b).
  \item \textbf{Thin, Specular, or Low-Friction Surfaces.} Noisy depth edges on thin rims, glossy plastics, and curved surfaces distort local normals and favor poses prone to rotational slip (Figure~\ref{fig:app_failures}c).
\end{enumerate}

\end{document}